\documentclass[letterpaper]{article} 
\usepackage{aaai2027}  
\usepackage[hyphens]{url}  
\usepackage{graphicx} 
\usepackage{natbib}  
\usepackage{caption} 
\usepackage{booktabs}

\usepackage{amsmath}
\usepackage{amsfonts}
\usepackage{amsthm}
\usepackage{xcolor}
\usepackage{xspace}
\usepackage[inline]{enumitem} 
\usepackage{dsfont}
\usepackage{subcaption}
\usepackage{tikz}
\usetikzlibrary{
    positioning,
    arrows.meta,
    calc,
    fit,
    backgrounds
}

\newtheorem{theorem}{Theorem}
\newtheorem{example}{Example}

\renewcommand{\vec}{\mathbf}
\newcommand{\m}{\mathcal{M}}

\newcommand{\afactor}{\sigma}
\newcommand{\focusperm}{\mathcal{F}}
\newcommand{\df}{DistFormer\xspace}

\newcommand{\somevar}{\vec V}
\newcommand{\somevarscalar}{V}

\newcommand{\inputvar}{\vec X}
\newcommand{\inputvarscalar}{X}
\newcommand{\ainput}{\vec x}
\newcommand{\outputvar}{\vec Y}
\newcommand{\outputvarscalar}{Y}
\newcommand{\aoutput}{\vec y}

\newcommand{\inputdim}{d}
\newcommand{\outputdim}{n}

\newcommand{\background}{\mathcal{B}}

\newcommand{\query}{\mathcal{Q}}

\newcommand{\adist}{p}

\newcommand{\true}{1}
\newcommand{\false}{0}

\newcommand{\independent}{\perp\!\!\!\perp}

\newcommand{\dataset}{D}
\newcommand{\nsamples}{m}

\newcommand{\params}{\ensuremath{\boldsymbol \theta}}

\newcommand{\aoutputscalar}{y}

\newcommand{\indicator}[1]{\mathds{1}_{#1}}
\newcommand{\expectation}[2]{\ensuremath{\mathbb{E}_{#1}\left[#2\right]}}

\newcommand{\mask}{\texttt{MASK}\xspace}

\newcommand{\wmc}{\sum_{\aoutput: \indicator{\aoutput}=1} \adist_{\params}^{\afactor}(\aoutput)}

\newcommand{\inconsloss}{\mathcal{L}_{\mathrm{Inc}}}
\newcommand{\libraloss}{\mathcal{L}_{\mathrm{Lib}}}
\newcommand{\suploss}{\mathcal{L}_{\mathrm{Sup}}}
\newcommand{\aligloss}{\mathcal{L}_{\mathrm{Al}}}

\title{Flexible Neurosymbolic Inference via Multiple Bayesian Network Factorizations}
\author {
  Zsolt Zombori\textsuperscript{\rm 1,\rm 2},
  Annegret Seibt\textsuperscript{\rm 1},
  Lennert De Smet\textsuperscript{\rm 1},
  Luc De Raedt\textsuperscript{\rm 1}
}
\affiliations {
    \textsuperscript{\rm 1}Department of Computer Science, KU Leuven, Belgium\\
    \textsuperscript{\rm 2}HUN-REN Alfr\'{e}d R\'{e}nyi Institute of Mathematics, Budapest, Hungary\\
    zombori@renyi.hu, annegret.seibt@kuleuven.be, lennert.desmet@kuleuven.be, luc.deraedt@kuleuven.be
}

\begin{document}

\maketitle
\begin{abstract}
    Neurosymbolic AI combines neural perception with symbolic
    reasoning by casting reasoning as probabilistic inference over
    symbolic variables conditioned on subsymbolic
    observations. However, scalability remains a major barrier, since
    exact and uncertainty-aware reasoning quickly becomes
    prohibitively expensive.
    We propose \df, an approximate framework that models one multivariate
    joint distribution via multiple Bayesian-network factorizations,
    all parametrized by one neural
    estimator.
    Maintaining alternative directed factorizations enables
    query-dependent tradeoffs between expensive exact inference and
    faster approximation.  During training, \df aligns the induced
    distributions to each other and to background knowledge using
    approximate objectives.
    Our experiments demonstrate that \df scales to setups where
    exact inference is infeasible and is competitive with existing
    approximate inference methods.
\end{abstract}

\begin{links}
    \link{Code}{https://github.com/zsoltzombori/distformer_public}
\end{links}

\section{Introduction}

Neurosymbolic (NeSy) AI combines the perceptual strength of neural models
with the structured reasoning capabilities of symbolic
systems. State-of-the-art approaches formulate reasoning as
probabilistic inference over symbolic variables conditioned on
subsymbolic observations, which has been shown to improve
interpretability and data efficiency \cite{semantic_loss,deepproblog, neurasp, scallop,deepstochlog,deeplog}.
However, these benefits remain limited by severe scalability
challenges. Symbolic inference is already NP-hard, and incorporating
uncertainty leads to \#P-hard problems, making exact inference
prohibitively expensive as the number of variables grows. 
This computational bottleneck is particularly limiting for neurosymbolic applications, where the underlying Bayesian networks are often densely connected.
As a result, a Bayesian network factorization that facilitates one
class of queries may remain inefficient for others.
Nevertheless,
existing approaches do commit to a single fixed representation of the
joint distribution of subsymbolic and symbolic variables that limits both scalability and
flexibility.

We propose \emph{Distribution Transformer (\df)}, a neurosymbolic framework that models a
conditional multivariate categorical distribution through multiple
deep Bayesian-network factorizations of the same underlying
distribution.
Importantly, \df jointly parametrizes all Bayesian networks with a single neural transformer.
It maintains several directed factorizations simultaneously instead of committing to a single factorization tailored to a specific inference task.
This range of representations facilitates efficient handling of different probabilistic queries and is particularly beneficial when not all symbolic variables are observed in all training
examples.
The representations are aligned to each other via an approximate objective to preserve a unified probabilistic semantics.
Moreover, \df supports incorporating
structural assumptions and symbolic
knowledge.

The key assumptions of \df are that all conditional probability
functions can be approximated by a single neural estimator and that it
is more efficient to use the same neural estimator in different
factorizations.  Both are standard in natural language processing where
a single model is used across diverse tokens and contexts, and are
supported by our empirical results (Sect.~\ref{sec:experiments}).
Together, a joint parametrization avoids maintaining a possibly
unmanageable number of neural estimators and enables transfer between
related conditional prediction tasks.

Many existing NeSy approaches~\cite{deepproblog,scallop,semantic_loss}
assume independence among symbolic variables for tractability. \df can
exploit such assumptions when available, but does not require them,
enabling it to model uncertainty arising from unobserved variables.

\begin{example}
    \label{ex:bar}
    Consider a bar where security cameras capture images of $k$
    customers, each represented as a subsymbolic variable. A perception
    model predicts whether each customer is aggressive, yielding binary
    symbolic variables $Agr_1, \dots, Agr_k$.
    Events such as $Fight$ and $Damage$ depend on the
    fraction of aggressive customers, while $Injury$ follows 
    from fights. Injuries trigger $Ambulance$ and damage triggers
    $Police$.
    Given either $Ambulance$ or $Police$ together with observational data on all subsymbolic inputs, the goal is to predict $Police$. 
\end{example}

\begin{figure}[ht!]
  \begin{minipage}{0.32\columnwidth} 
    \centering
    \resizebox{0.95\columnwidth}{!}{%

\begin{tikzpicture}[
    >=Latex,
    latent/.style={ 
        circle,
        draw,
        thick,
        minimum width=18mm,
        minimum height=18mm,
        inner sep=0pt,
        font=\fontsize{14}{14}\selectfont,
        fill=blue!5
    },
    output/.style={ 
        circle,
        draw,
        thick,
        minimum width=18mm,
        minimum height=18mm,
        inner sep=0pt,
        font=\fontsize{14}{14}\selectfont,
        fill=green!5
    },
    inputnode/.style={ 
        rectangle,
        rounded corners=2pt,
        draw,
        thick,
        minimum width=12mm,
        minimum height=9mm,
        fill=orange!20
    },
    dep/.style={ 
      ->,
        ultra thick 
    },
    depdet/.style={ 
        ->,
        ultra thick
    },
    percept/.style={ 
        ->,
        dashed,
        gray!70,
        thick
    }
]


\node[inputnode] (img1) {\includegraphics[width=8mm]{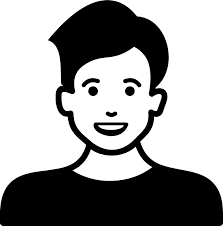}};
\node[inputnode, right=8mm of img1] (img2) {\includegraphics[width=8mm]{images/person_pictogram.png}};
\node[right=6mm of img2] (dots) {$\cdots$};
\node[inputnode, right=6mm of dots] (imgk) {\includegraphics[width=8mm]{images/person_pictogram.png}};


\node[latent, below=12mm of img1] (d1) {$Agr_1$};
\node[latent, below=12mm of img2] (d2) {$Agr_2$};
\node[below=20mm of dots] (ddots) {$\cdots$};
\node[latent, below=12mm of imgk] (dk) {$Agr_k$};

\draw[percept] (img1) -- (d1);
\draw[percept] (img2) -- (d2);
\draw[percept] (imgk) -- (dk);


\node[latent, below=20mm of $(d1)!0.5!(d2)$] (fight) {Fight};

\draw[depdet] (d1) -- (fight);
\draw[depdet] (d2) -- (fight);
\draw[depdet] (dk) -- (fight);


\node[latent, right=20mm of fight] (damage) {Damage};

\draw[depdet] (d1) -- (damage);
\draw[depdet] (d2) -- (damage);
\draw[depdet] (dk) -- (damage);


\node[latent, below=12mm of $(fight)!0.5!(damage)$] (injury) {Injury};
\node[output, below=22mm of fight] (ambulance) {Amb.};
\node[output, below=22mm of damage] (police) {Police};

\draw[dep] (fight) -- (injury);
\draw[depdet] (injury) -- (ambulance);

\draw[depdet] (damage) -- (police);

\end{tikzpicture}
    }
    \subcaption{Graph A}
  \end{minipage}
  \hfill
  \vrule width 0.4pt
  \hfill
  \begin{minipage}{0.32\columnwidth} 
    \centering
    \resizebox{0.95\columnwidth}{!}{%

\begin{tikzpicture}[
    >=Latex,
    latent/.style={ 
        circle,
        draw,
        thick,
        minimum width=18mm,
        minimum height=18mm,
        inner sep=0pt,
        font=\fontsize{14}{14}\selectfont,
        fill=blue!5
    },
    output/.style={ 
        circle,
        draw,
        thick,
        minimum width=18mm,
        minimum height=18mm,
        inner sep=0pt,
        font=\fontsize{14}{14}\selectfont,
        fill=green!5
    },
    inputnode/.style={ 
        rectangle,
        rounded corners=2pt,
        draw,
        thick,
        minimum width=12mm,
        minimum height=9mm,
        fill=orange!20
    },
    dep/.style={ 
      ->,
        ultra thick 
    },
    depdet/.style={ 
        ->,
        ultra thick
    },
    percept/.style={ 
        ->,
        dashed,
        gray!70,
        thick
    }
]


\node[inputnode] (img1) {\includegraphics[width=8mm]{images/person_pictogram.png}};
\node[inputnode, right=8mm of img1] (img2) {\includegraphics[width=8mm]{images/person_pictogram.png}};
\node[right=6mm of img2] (dots) {$\cdots$};
\node[inputnode, right=6mm of dots] (imgk) {\includegraphics[width=8mm]{images/person_pictogram.png}};

\node[output, below=12mm of dots] (ambulance) {Amb.};

\draw[percept] (img1) -- (ambulance);
\draw[percept] (img2) -- (ambulance);
\draw[percept] (imgk) -- (ambulance);

\node[latent, left=15mm of ambulance] (injury) {Injury};
\draw[depdet] (ambulance) -- (injury);

\node[latent, below=38mm of $(img1)!0.5!(img2)$] (fight) {Fight};
\node[latent, right=20mm of fight] (damage) {Damage};

\draw[dep] (injury) -- (fight);
\draw[dep] (fight) -- (damage);

\draw[percept] (img1) to[bend left=40] (fight);
\draw[percept] (img2) -- (fight);
\draw[percept] (imgk) to[bend right=20] (fight);
\draw[percept] (img1) -- (damage);
\draw[percept] (img2) to[bend left=50] (damage);
\draw[percept] (imgk) -- (damage);

\node[latent, below=58mm of img1] (d1) {$Agr_1$};
\node[latent, below=58mm of img2] (d2) {$Agr_2$};
\node[below=66mm of dots] (ddots) {$\cdots$};
\node[latent, below=58mm of imgk] (dk) {$Agr_k$};

\draw[dep] (fight) -- (d1);
\draw[dep] (fight) -- (d2);
\draw[dep] (fight) -- (dk);

\draw[dep] (damage) -- (d1);
\draw[dep] (damage) -- (d2);
\draw[dep] (damage) -- (dk);

\draw[percept] (img1) to[bend right=10] (d1);
\draw[percept] (img2) -- (d2);
\draw[percept] (imgk) to[bend left=10] (dk);

\node[output, below=53mm of ambulance] (police) {Police};

\draw[depdet] (damage) -- (police);

\end{tikzpicture}
    }
    \subcaption{Graph B}

  \end{minipage}
  \hfill
  \vrule width 0.4pt
  \hfill
  \begin{minipage}{0.32\columnwidth} 
    \centering
    \resizebox{0.95\columnwidth}{!}{%

\begin{tikzpicture}[
    >=Latex,
    latent/.style={ 
        circle,
        draw,
        thick,
        minimum width=18mm,
        minimum height=18mm,
        inner sep=0pt,
        font=\fontsize{14}{14}\selectfont,
        fill=blue!5
    },
    output/.style={ 
        circle,
        draw,
        thick,
        minimum width=18mm,
        minimum height=18mm,
        inner sep=0pt,
        font=\fontsize{14}{14}\selectfont,
        fill=green!5
    },
    inputnode/.style={ 
        rectangle,
        rounded corners=2pt,
        draw,
        thick,
        minimum width=12mm,
        minimum height=9mm,
        fill=orange!20
    },
    dep/.style={ 
      ->,
        ultra thick 
    },
    depdet/.style={ 
        ->,
        ultra thick
    },
    percept/.style={ 
        ->,
        dashed,
        gray!70,
        thick
    }
]


\node[inputnode] (img1) {\includegraphics[width=8mm]{images/person_pictogram.png}};
\node[inputnode, right=8mm of img1] (img2) {\includegraphics[width=8mm]{images/person_pictogram.png}};
\node[right=6mm of img2] (dots) {$\cdots$};
\node[inputnode, right=6mm of dots] (imgk) {\includegraphics[width=8mm]{images/person_pictogram.png}};

\node[output, below=10mm of dots] (police) {Police};

\node[latent, below=24mm of img1] (d1) {$Agr_1$};
\node[latent, below=24mm of img2] (d2) {$Agr_2$};
\node[below=33mm of dots] (ddots) {$\cdots$};
\node[latent, below=24mm of imgk] (dk) {$Agr_k$};

\node[latent, below=20mm of $(d1)!0.5!(d2)$] (fight) {Fight};
\node[latent, right=20mm of fight] (damage) {Damage};

\node[latent, below=10mm of fight] (injury) {Injury};
\node[output, below=10mm of damage] (ambulance) {Amb.};

\draw[dep] (police) -- (d1);
\draw[dep] (police) -- (d2);
\draw[dep] (police) -- (dk);

\draw[depdet] (d1) -- (fight);
\draw[depdet] (d2) -- (fight);
\draw[depdet] (dk) -- (fight);
\draw[depdet] (police) to[bend left=20] (fight);

\draw[dep] (d1) -- (damage);
\draw[dep] (d2) -- (damage);
\draw[dep] (dk) -- (damage);
\draw[dep] (police) -- (damage);
\draw[dep] (fight) -- (damage);

\draw[dep] (fight) -- (injury);
\draw[dep] (police) to[bend left=20] (injury);

\draw[depdet] (injury) -- (ambulance);

\draw[percept] (img1) -- (police);
\draw[percept] (img2) -- (police);
\draw[percept] (imgk) -- (police);

\draw[percept] (img1) -- (d1);
\draw[percept] (img2) -- (d2);
\draw[percept] (imgk) -- (dk);

\end{tikzpicture}
    }
    \subcaption{Graph C}
  \end{minipage}

\caption{Three BN factorizations of the scenario of
  Example~\ref{ex:bar}. Solid (dashed) edges represent dependence on
  symbolic (subsymbolic) variables. Green nodes identify supervision
  variables.  Graph~A is the most compact and is causal, while Graph~B
  and C allow efficient marginalization of the supervision variables
  $Ambulance$ and $Police$ as they depend only on subsymbolic inputs.
}
\label{fig:bnexample}

\end{figure}

To model the joint distribution of $Agr_1, \dots, Agr_k$, $Fight$,
$Damage$, $Injury$, $Ambulance$, and $Police$ in Example~\ref{ex:bar}, we can use
a set of 
different Bayesian network factorizations, which can lead to
substantially different computational costs for
inference and learning (Fig.~\ref{fig:bnexample}).

Instead of selecting one of these factorizations, \df jointly trains all
of them to approximate the target distribution. This way, each of the
factorizations provides an alternative, parallel representation of the
learned distribution and any of them can be used to answer
queries. The choice can be driven by the tradeoff between efficiency
and reliability. In our example, Graph~B and Graph~C provide fast
approximate prediction for $Ambulance$ and $Police$. In contrast,
Graph~A requires a simpler task from the neural predictor (predict the
$Agr_i$ values from the images, instead of $Police$) and maximally
leverages available knowledge by directly computing the value for
$Police$ from that of the $Agr_i$ variables.

In short, our main contributions are the following.
\begin{enumerate*}[label=\textbf{(\arabic*)}]
    \item We introduce \emph{\df}, a neurosymbolic framework that
      enables efficient and flexible inference through multiple
      Bayesian network factorizations (Sect.~\ref{sec:method}).
    \item We empirically evaluate \emph{\df} and show that it is
      highly competitive with state-of-the-art approximate methods on
      several well-known NeSy benchmarks (Sect.~\ref{sec:experiments}).
\end{enumerate*}

\section{Problem Statement}
\label{sec:problem_statement}

Neurosymbolic reasoning can be viewed as probabilistic inference over
symbolic variables conditioned on subsymbolic observations, where some
computations are most naturally handled by neural predictors and
others by symbolic reasoning tools~\cite{semantic_loss,deepproblog,neurasp,scallop,deepstochlog,deeplog}.

More formally, we consider a vector of $\inputdim$ \emph{subsymbolic
input variables} $\inputvar$,
a vector of
$\outputdim$ categorical \emph{symbolic output variables} $\outputvar$
and conditional joint probability distributions $\adist(\outputvar
\mid \inputvar = \ainput)$ over output variables $\outputvar$ given an
assignment $\ainput$ to the input variables $\inputvar$.
Subsymbolic inputs are often tensors of reals: they represent raw data, e.g.,
images or text. Symbolic variables represent interpretable properties
of the input, along with values derived from them via background
knowledge.
For any vector of variables $\somevar$, integer $i$ and sequence of
integers $I$, we use $\somevarscalar_i$ to denote the $i^{\text{th}}$ variable and
$\somevar_I$ to denote the sequence of variables specified by $I$.

We consider learning settings where we approximate $\adist(\outputvar
\mid \inputvar = \ainput)$ by combining background knowledge with a
finite dataset of partially labelled samples.
Let $\background$ denote background knowledge
consisting of
the following types of statements:
\begin{itemize}
\item \textbf{Conditional probabilities}: For instance,
    $\forall \ainput
      \
      \adist(\outputvarscalar_3=\true
      \mid
      \outputvarscalar_1=\true, 
      \outputvarscalar_2=\true,
      \inputvar = \ainput
      )=0.4$.
      They include logical rules; e.g.
      $\forall \ainput
      \
      \adist(\outputvarscalar_3=\true
      \mid
      \outputvarscalar_1=\true,
      \outputvarscalar_2=\true,
      \inputvar = \ainput
      )=1.0$ states
      that $\outputvarscalar_3$ is $1$ whenever both
      $\outputvarscalar_1$ and $\outputvarscalar_2$ are $1$.      
    \item \textbf{Independence statements}: Marginal 
          $(\outputvarscalar_1 \independent \outputvarscalar_2)$,
	  conditional
          $(\outputvarscalar_1 \independent \outputvarscalar_2
              \mid \outputvarscalar_3)$, and context-specific 
          $(\outputvarscalar_1 \independent \outputvarscalar_2 \mid
              \outputvarscalar_3=\false)$ independencies.
              We assume that independence statements are not conditioned on subsymbolic variables.
\end{itemize}
We assume that $\adist(\outputvar
\mid \inputvar)$ is consistent with background
$\background$, i.e. for any input $\ainput$, each
statement in $\background$ holds for the distribution $\adist(\outputvar
\mid \inputvar = \ainput)$.
Furthermore, we also assume a finite dataset $\dataset =
\big\{\big(\ainput^{(j)}, \outputvar_{I_j}^{(j)} =
\aoutput_{I_j}^{(j)}\big)\big\}_{j=1}^{\nsamples}$ of \emph{weakly
supervised} i.i.d. samples, i.e. input-label pairs from
$\adist(\outputvar_{I_j}, \inputvar)$. Each input is a full assignment
of the subsymbolic variables.  However, the output label can be
partial and only specifies values of output variables in
$\outputvar_{I_j}$.  The sets of output variables
$\outputvar_{I_j}$, $j = 1,\dots,\nsamples$ for which the output label
is observed in some sample are called \emph{supervision variable
sets}.

Given a parametric class of conditional distributions
$\adist_{\params}(\outputvar \mid \inputvar = \ainput)$ as hypothesis
class, the learning task is to find the parameters $\params$ such that
$\adist_{\params}(\outputvar \mid \inputvar = \ainput)$ provides a good
approximation for $\adist(\outputvar \mid \inputvar = \ainput)$.
The learned model is evaluated on its ability to correctly predict
some selected set of variables, which we refer to as \emph{query
variables} $\query$.

\section{Related Work}
\label{sec:related}

A common probabilistic approach to neurosymbolic learning is to fix a
single compact Bayesian factorization and directly optimize the
likelihood of the supervision, as in DeepProbLog~\cite{deepproblog}, Scallop~\cite{scallop} or
NeurASP~\cite{neurasp}.
These methods rely on an expensive
knowledge-compilation step that produces a probabilistic circuit for
exact or approximate likelihood computation.
Compilation can become infeasible as the number
of variables or the complexity of the background knowledge increases.
In contrast, \df avoids compilation and provides an anytime approximation
that improves as training progresses.

Several works employ neural models to parametrize joint probability
distributions.  Probabilistic Neural Circuits (PNCs)~\cite{pnc} allow
for neural estimators to parametrize the mixture weights in a
probabilistic circuit~\cite{pcatlas}.  They ensure certain tractable
queries through structural restrictions on the circuit that also limit
expressivity.  Intuitively, PNCs learn an ensemble of
structurally limited Bayesian networks that share the same
factorization, while \df learns a set of distinct fully expressive
factorizations with a shared parametrization.

The most closely related frameworks to \df are A-NeSI~\cite{anesy} and
NeSyDM~\cite{nesy_diffusion}.  A-NeSI avoids symbolic computation
entirely by learning a neural inference model that
approximates the (exact) probabilistic inference step
conditioned on the
subsymbolic inputs.  This approach enables fast likelihood
computation, but does not support multiple queries and cannot
incorporate background knowledge as \df does.
NeSyDM learns a diffusion model approximation of a subset of the
symbolic variables called \emph{concepts} that are assumed to
deterministically determine the query variables.  Moreover, it still
has to marginalize over all concepts to compute the likelihood of the
supervision and query variables, which requires structural
restrictions to maintain tractability.  \df instead maintains full
expressivity and computes the likelihood with a constant number of
network evaluations by jointly learning multiple factorizations.

Finally, the masked transformer architecture in \df is related to
diffusion language models (dLLMs)~\cite{dLLM_llada,dLLM_dream}, which
also support flexible generation orders. dLLMs train predictors for
variables conditioned on complementary subsets selected during training,
but do not explicitly align the distributions induced by different
generation orders. In contrast, \df conditions on Bayesian-factorization
parents and explicitly aligns a fixed collection of factorizations.
Moreover, prior results suggest that dLLMs benefit less from flexible
generation orders than from the standard left-to-right order
\cite{adaptive_parallel_decoding}, whereas \df exhibits relatively
similar performance across factorizations.
Any-order autoregressive models~\cite{aoarm} and the Universal
Marginalizer~\cite{universal_marginalizer} also answer arbitrary
conditional queries with one masked network, but they are trained on
fully observed samples and do not use background knowledge.
Table~\ref{tab:comparison} in App.~\ref{app:method_comparison} compares these
approaches with \df.

\section{Introducing \df}
\label{sec:method}

We aim to learn a parametrized approximation
$\adist_{\params}(\outputvar \mid \inputvar)$
of the true joint conditional distribution
$\adist(\outputvar \mid \inputvar)$.
We focus on constructing an architecture that can represent any
conditional distribution and that facilitates tractable computation
during both training and evaluation.  Our proposal is based on the
observation that in a NeSy task all involved computation steps require calculating
the conditional marginal probability of a fixed set of symbolic
variables given subsymbolic inputs and that different representations
support the efficient computation of different conditional marginals.

\df maintains a collection of neurally parametrized conditional
Bayesian networks called \emph{focus distributions}.  Each focus
distribution uses a \emph{different factorization} to model the joint
distribution $\adist_{\params}(\outputvar \mid \inputvar)$, while
parametrizing all conditional probability functions in every node of
every graph with a \emph{shared neural estimator}.
That is, the same neural network is used to predict the
conditional distribution $\adist_{\params}(\outputvarscalar \mid
pa(\outputvarscalar))$ of each symbolic variable $\outputvarscalar$
given its parents
in each
Bayesian network.

\begin{figure}[ht!]
  \centering
  \resizebox{0.95\columnwidth}{!}{%

\begin{tikzpicture}[
    >=Latex,
    font=\small,
    line cap=round,
    line join=round,
    io/.style={
        draw,
        rounded corners=2pt,
        minimum width=1.1cm,
        minimum height=0.5cm,
        inner sep=2pt,
        fill=blue!7,
        align=center,
        font=\scriptsize
    },
    sub/.style={
        draw,
        rounded corners=2pt,
        minimum width=1.1cm,
        minimum height=0.5cm,
        inner sep=2pt,
        fill=gray!12,
        align=center
    },
    model/.style={
        draw,
        thick,
        rounded corners=4pt,
        minimum width=3.0cm,
        minimum height=2.0cm,
        fill=green!10,
        align=center
    }
]


\node[model] (m) {
  {\Large $\m_{\params}$}\\[2mm]
Neural estimator
};


\def\dx{1.55}

\node[io] (i1) at ($(-3.1,-2.0)$) {$\aoutputscalar_1$};
\node[io] (i2) at ($(i1)+(\dx,0)$) {$\aoutputscalar_2$};
\node[io] (i3) at ($(i2)+(\dx,0)$) {\mask};
\node at ($(i3)+(1.2,0)$) {$\cdots$};
\node[io] (i4) at ($(i3)+(2.5,0)$) {$\aoutputscalar_{\outputdim}$};


\node[io] (o1) at ($(i1)+(0,4.0)$) {$p(\outputvarscalar_1 \!\mid\! \cdots)$};
\node[io] (o2) at ($(i2)+(0,4.0)$) {$p(\outputvarscalar_2 \!\mid\! \cdots)$};
\node[io] (o3) at ($(i3)+(0,4.0)$) {$p(\outputvarscalar_3 \!\mid\! \cdots)$};
\node at ($(o3)+(1.2,0)$) {$\cdots$};
\node[io] (o4) at ($(i4)+(0,4.0)$) {$p(\outputvarscalar_{\outputdim} \!\mid\! \cdots)$};


\foreach \x/\off in {
    i1/-0.9,
    i2/-0.3,
    i3/0.3,
    i4/0.9
}{
    \draw[->,thick]
    (\x.north)
    -- ++(0,0.25)
    -| ($(m.south)+(\off,0)$);
}


\foreach \x/\off in {
    o1/-0.9,
    o2/-0.3,
    o3/0.3,
    o4/0.9
}{
    \draw[->,thick]
    ($(m.north)+(\off,0)$)
    |- ($( \x.south)+(0,-0.45)$)
    -- (\x.south);
}


\node[sub] (s1)
at ($(m.west)+(-3.0,1.2)$)
{\includegraphics[width=4mm]{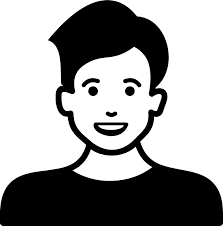}};

\node[sub] (s2)
at ($(s1)+(0,-0.7)$)
{\mask};

\node[sub] (s3)
at ($(s2)+(0,-0.7)$)
{\includegraphics[width=4mm]{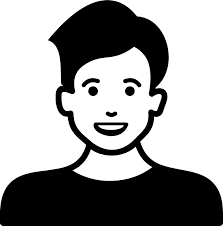}};

\node
at ($(s3)+(0,-0.7)$)
{$\cdots$};

\node[sub] (s4)
at ($(s3)+(0,-1.4)$)
{\includegraphics[width=4mm]{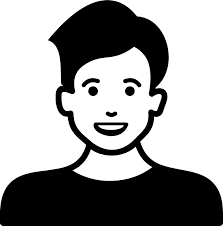}};


\foreach \x/\y in {
    s1/0.8,
    s2/0.25,
    s3/-0.25,
    s4/-0.8
}{
    \draw[->,thick]
    (\x.east)
    -- ++(0.45,0)
    |- ($(m.west)+(0,\y)$);
}

\end{tikzpicture}

  }

  \caption{The neural estimator model $\m_{\params}$ receives an assignment $(\ainput, \aoutput)$ with \mask indicating variables whose value is not given in the condition. Its output is a probability distribution for each symbolic variable conditioned on the inputs.
  }
\label{fig:architecture}

\end{figure}

Each factorization gives rise to different
\emph{conditional probability functions (CPFs)} with
different inputs for each variable.
We overcome this mismatch using a masked
transformer, a standard solution in language processing: the
input of the model is a sequence of values, one for each variable,
with a special \mask token indicating variables whose value is not
given in the condition (Fig.~\ref{fig:architecture}).

To avoid confusion, we use \emph{(graph)} \emph{factorization} to
refer to the Bayesian network structure and \emph{estimator} for the
neural conditional estimator.

\subsection{Collection of Bayesian Networks}

%

Let $\afactor$ be a graph factorization and let
$pa_{\afactor}(\outputvarscalar)$ denote the parent
variables of $\outputvarscalar$ in $\afactor$.
Furthermore, let
$\overline{pa}_{\afactor}(\outputvarscalar, \ainput, \aoutput)$ denote
the partial assignment to the parents of $\outputvarscalar$ coming
from the input $\ainput$ and output $\aoutput$.
When clear from the context, we will omit $\ainput, \aoutput$ and write
$\overline{pa}_{\afactor}(\outputvarscalar)$.
Then the
conditional probability 
of output assignment $\aoutput$ given input assignment $\ainput$
can be written as
\begin{equation}
  \label{eq:chainrule}
  \adist(\aoutput \mid \inputvar = \ainput) = 
  \prod_{1 \leq i \leq \outputdim}
  \adist(\aoutputscalar_i
  \mid
  pa_{\afactor}(\outputvarscalar_i) = \overline{pa}_{\afactor}(\outputvarscalar_i))
\end{equation}
%

Computing the marginal probability of $\outputvarscalar_i=\aoutputscalar_i$
in a Bayesian network is known to be \#P-complete in general. However,
the exact cost heavily depends on $\afactor$ and $\outputvarscalar_i$:
explicit marginalization is required only over variables that are
ancestors of $\outputvarscalar_i$ according to $\afactor$.
In particular, if $\outputvarscalar_i$
only has subsymbolic ancestors, then $\adist(\aoutputscalar_i \mid
\inputvar=\ainput)$ can be obtained via a simple lookup of the
corresponding CPF.

Training and evaluation require computing and optimizing the marginal
conditional probability of the supervision and query variable sets,
respectively.  In light of the interplay between the factorization and
the cost of marginal probability computation, \df represents the
target distribution as a collection of Bayesian factorizations where
each factorization supports marginal probability computation of one
query or supervision variable set with a constant number of network
evaluations, by placing that set first.  Furthermore,
additional factorizations can be included due to their alignment with
the background: they allow easier generation of consistent outputs and
can provide more explainable query answers.  The total set of
factorizations is referred to as the \emph{focus factorizations}
(App.~\ref{app:focusfactorizations}).

\begin{example}[Bar example - focus factorizations]
  Our proposed solution is to train Graphs A, B and C (Fig.~\ref{fig:bnexample}) jointly.
  Graphs B and C
  enable efficient supervision likelihood optimization during
  training, while graph~A allows for exploiting background knowledge:
  it can generate consistent outputs needed for training and provides
  more interpretable answers to queries during inference.
\end{example}

\subsection{Exploiting Background Knowledge}
As described in Sect.~\ref{sec:problem_statement}, background knowledge
$\background$ consists of two types of statements: independence
statements and conditional probabilities.

Independence statements are used in the construction of the Bayesian
factorizations by removing unnecessary edges.
Context-specific independencies are applied dynamically during inference.

Known conditional probabilities can be used to provide a more accurate
probability estimate of output assignment $\aoutput$ given input
assignment $\ainput$. Eq.~\ref{eq:chainrule} breaks the probability of
$\adist(\aoutput \mid \inputvar = \ainput)$ into a product of
conditional probabilities $\adist(\aoutputscalar_i \mid
pa_{\afactor}(\outputvarscalar_i) =
\overline{pa}_{\afactor}(\outputvarscalar_i))$ and each element is
approximated by a neural estimator $\adist_{\params}(\aoutputscalar_i
\mid pa_{\afactor}(\outputvarscalar_i) =
\overline{pa}_{\afactor}(\outputvarscalar_i))$ using parameters
$\params$. However, if any of the factors in the product is given, it
is used instead of its estimate.  Background knowledge is particularly
useful in the presence of hard logic rules. As these rules make some
output assignments inconsistent, we can
filter them during sampling.  We exploit
consistent sampling during both training and evaluation.

\subsection{Joint Neural Approximation of all CPFs}

A key component of \df is that each conditional probability function
in the collection of Bayesian networks shares the same neural
estimator. Although the conditional probability functions
$\adist(\aoutputscalar_i \mid pa_{\afactor}(\outputvarscalar_i))$ have
a conditioning set that varies for different $\outputvarscalar_i$ and
different factorizations $\afactor$, they can still be represented by
a shared neural estimator $\m_{\params}$ for all $\outputvarscalar_i$
and all $\afactor$ by using a masked transformer architecture.
Crucially, a shared neural parametrization enables transfer between
related conditional prediction tasks arising from different
factorizations.

While variable $\outputvarscalar_i$ generally requires
different conditional probability estimates across different graphs,
they can still share substantial structure.
For example, in Fig.~\ref{fig:bnexample}, $Police$ has the same
parents in Graphs A and B. More commonly, the parent sets partially
overlap, e.g., $Fight$ depends only on the variables $Agr_i$ in
Graph~A, whereas it additionally depends on $Police$ in Graph~C.
Nevertheless, the two prediction tasks remain
strongly correlated: if one configuration of the $Agr_i$ variables
makes $Fight=\true$ more likely than another in Graph~A, the same
tendency will typically persist even when conditioning on $Police$.
Consequently, a neural estimator that has learned to estimate the
conditional probabilities in one factorization can transfer this
knowledge to another factorization and only needs to learn how the
additional evidence modifies the prediction.  Modeling all CPFs using
a shared neural estimator can be viewed as representing the entire
distribution in a single set of parameters, where individual CPFs are
induced by masking the variables on which they are not conditioned.
In
Sect.~\ref{sec:experiments} we provide empirical evidence that the
jointly parametrized factorizations are indeed easier to align and
that aligning the focus factorizations also leads to a considerable
alignment of randomly chosen other factorizations of the same
distribution.
These results indicate that the neural estimator indeed learns to
approximate the entire distribution.

The input of $\m_{\params}$ is a partial
assignment to the parent set. The output
is a vector of probability distributions with one entry for each
symbolic variable. The output entries are interpreted as univariate marginal
probability distributions of the symbolic variables given the input conditions.

In order to make $\m$ compatible with any parent set, we represent its
input as a vector with one entry for each variable and a special \mask
token indicates non-parent values.
Given partial assignment $a$, let
$\widehat{a}$ denote the corresponding masked vector.
Then, we get the approximated conditional probability
\begin{align}
  & \adist_{\params}^{\afactor}(\aoutputscalar_i \mid
  pa_{\afactor}(\outputvarscalar_i) = \overline{pa}_{\afactor}(\outputvarscalar_i))
  =
  \m_{\params}(\widehat{\overline{pa}_{\afactor}(\outputvarscalar_i)})_i(\aoutputscalar_i),
\end{align}
where $\widehat{\overline{pa}_{\afactor}(\outputvarscalar_i)}$ is the masked vector corresponding to the parent assignment $\overline{pa}_{\afactor}(\outputvarscalar_i)$.
The neural estimator gives a compact representation of all CPFs of all
factorizations.

\begin{example}
  The CPF of variable $Fight$ in Graph~A of Fig.~\ref{fig:bnexample}
  is given by $\m(\widehat{a})_{i_{F}}$ where
  $i_{F}$ is the index identifying the $Fight$ node and $a$ is an assignment to all and only $Agr_i$ variables.
  Similarly, the CPF of variable $Ambulance$ in Graph~B of
  Fig.~\ref{fig:bnexample} is obtained by $\m(\widehat{b})_{i_{A}}$ where $i_{A}$ is the index identifying the
  $Ambulance$ node and $b$ is an assignment to all subsymbolic images.
\end{example}

The conditional probability estimates provided by $\m_{\params}$ induce a conditional distribution over total output assignments:
\begin{equation}
  \adist_{\params}^{\afactor}(\aoutput \mid \ainput)
  =  \prod_{1 \leq i \leq \outputdim} \m_{\params}(\widehat{\overline{pa}_{\afactor}(\outputvarscalar_i)})_i(\aoutputscalar_i)
  \label{eq:m_sigma}
\end{equation}
Eq.~\ref{eq:m_sigma} is a product of estimated conditional
probabilities predicted by the neural estimator. As described above,
in case some of the conditional probabilities are given in
$\background$, we replace the estimate with the given value.

While the probabilities given by Eq.~\ref{eq:m_sigma} form a valid
probability distribution by definition of $\m_{\params}$, different
factorizations $\afactor_1$ and $\afactor_2$ can give rise to
different distributions.  That is, it could be that
$\adist_{\params}^{\afactor_1}(\aoutput \mid \ainput) \neq
\adist_{\params}^{\afactor_2}(\aoutput \mid \ainput)$.

Our choice of representing neurosymbolic distributions as Bayesian
networks has the advantage that this family offers full generality,
i.e. any distribution can be represented as a Bayesian network.  The
only simplifying assumptions are those that arise from the provided
background knowledge that is expressed as probabilistic statements and
independencies.
\citet{independenceassumption} argues that greater
model expressivity helps optimization as it allows the model to
accurately capture uncertainty over multiple plausible solutions.
We indeed show in Sect.~\ref{sec:experiments} that \df's expressivity
helps to outperform other methods in predicting unsupervised variables
and leads to better awareness of reasoning shortcuts \cite{bears},
i.e. to calibrated uncertainty over the alternative assignments that
satisfy the supervision.


\section{Training Objectives}
\label{sec:training}

The neural estimator $\m_{\params}$ implicitly parametrizes separate
joint distributions for all possible factorizations.  As considering
all possible factorizations during training is infeasible, we focus on
a limited set of \emph{focus factorizations} $\focusperm$ with
corresponding focus distributions.  The focus distributions together
with the shared neural estimator $\m_{\params}$ make up the \df model
that ideally satisfies three desiderata.  First, we want to maximize
the likelihood of the observed dataset $\dataset$ across all focus
distributions.  Second, we want to ensure that all focus distributions
are consistent with the background knowledge.  Finally, we want focus
distributions to be \emph{aligned}, i.e. they should approximately
represent the same distribution.  Consequently, the \df training
objective has three components each corresponding to one desideratum.

We provide loss functions for each training pair $(\ainput,
\outputvar_I = \aoutput_I)$.  To simplify the notation, we remove
explicit conditioning on $\ainput$ and write
$\adist_{\params}(\aoutput)$ instead of $\adist_{\params}(\aoutput \mid
\inputvar = \ainput)$.

\subsection{Likelihood Loss}
Given supervision $\outputvar_I = \aoutput_I$, we select a focus
factorization $\afactor \in \focusperm$ in which $pa(\outputvar_I)$
consists entirely of subsymbolic variables and symbolic variables in
$\outputvar_I$.  Such a factorization makes the likelihood computation
easy as it requires at most $|I|$ neural estimations. Hence, it allows
us to directly and tractably minimize the negative log-likelihood $\suploss$ of the
training sample under $\afactor$:
\begin{align*}
  - \log \adist_{\params}^{\afactor}(\aoutput_I)
  = &  - \log \prod_{i \in I} \adist_{\params}^{\afactor}(\aoutputscalar_i \mid pa_{\afactor}(\outputvarscalar_i) = \overline{pa}_{\afactor}(\outputvarscalar_i)) \\
  = & - \sum_{i \in I} \log \m_{\params}(\widehat{\overline{pa}_{\afactor}(\outputvarscalar_i)})_i(\aoutputscalar_i).
\end{align*}

\subsection{Consistency Loss}
In case background $\background$ contains hard logical rules, then for
all focus factorizations, the predicted output should be consistent
with $\background$.  Hence, we aim to minimize the negative
log-likelihood of samples consistent with $\background$ across all
focus distributions:
\begin{align}
  \label{eq:consistency}
  - \sum_{\afactor \in \focusperm} \log \expectation{\aoutput\sim \adist_{\params}^{\afactor}}{\indicator{\aoutput}} = 
  - \sum_{\afactor \in \focusperm} \log \sum_{\aoutput: \indicator{\aoutput}=1} \adist_{\params}^{\afactor}(\aoutput),
\end{align}
where $\indicator{\aoutput} \in \{0,1\}$ indicates whether $\aoutput$
is consistent with $\background$.

The optimization of Eq.~\ref{eq:consistency} is challenging for two
reasons that require separate solutions.  First, \citet{libra} shows
that optimizing Eq.~\ref{eq:consistency} with gradient descent
introduces a winner-take-all bias: consistent outputs with initially
higher probabilities across factorizations $p^{\afactor}_{\params}$ receive higher gradients and are hence encouraged
to become even larger with respect to other consistent outputs.  We
refer to this as the \emph{sgd-bias}.  Second,
Eq.~\ref{eq:consistency} involves computing generally intractable
weighted model counts of consistent outputs.
The intractability leads us to a sampling-based
approximation that introduces a similar
bias; highly
probable outputs are sampled more often and are further reinforced,
driving the estimator to overconfident predictions over a small number
of consistent outputs.
We refer to this as the \emph{sampling-bias}.  These two biases are
addressed separately by developing and testing two loss functions: a
joint solution to both biases remains future work.

\subsubsection{Inconsistency Loss}

The sampling-bias can be mitigated by reformulating the
\emph{consistency loss} (Eq.~\ref{eq:consistency}) in terms of
\emph{inconsistent} outputs.  Specifically, instead of sampling
consistent outputs and reinforcing them, we sample inconsistent
outputs and penalize them:
\begin{align*}
  - \sum_{\afactor \in \focusperm} \log \sum_{\aoutput: \indicator{\aoutput}=1} \adist_{\params}^{\afactor}(\aoutput)
  & = - \sum_{\afactor \in \focusperm} \log \left( 1- \sum_{\aoutput: \indicator{\aoutput}=0} \adist_{\params}^{\afactor}(\aoutput) \right)
\end{align*}
This way, high probability inconsistent outputs
become less probable, which ensures that other inconsistent outputs
also get sampled eventually.
The gradient then becomes:
\begin{align*}
  & -  \sum_{\afactor \in \focusperm} \frac{1}{1- \sum_{\aoutput: \indicator{\aoutput}=0} \adist_{\params}^{\afactor}(\aoutput)}
  \sum_{\aoutput: \indicator{\aoutput}=0} - \nabla_{\params} \adist_{\params}^{\afactor}(\aoutput) \\
  = & \sum_{\afactor \in \focusperm} \frac{1}{\wmc}
  \sum_{\aoutput: \indicator{\aoutput}=0} \nabla_{\params} \adist_{\params}^{\afactor}(\aoutput) \\
  = & \sum_{\afactor \in \focusperm} \frac{1}{\wmc} \sum_{\aoutput: \indicator{\aoutput}=0} \adist_{\params}^{\afactor}(\aoutput) \nabla_{\params} \log \adist_{\params}^{\afactor}(\aoutput)
\end{align*}
This gradient may not lead to stable learning, because
$\nabla_{\params} \log \adist_{\params}^{\afactor}(\aoutput)$ tends to
infinity as $\adist_{\params}^{\afactor}(\aoutput)$ approaches zero.
As a result, the smaller the probability of an inconsistent
assignment, the harder the optimizer will try to further reduce it.
This phenomenon has been observed in several contexts, e.g. \cite{gan}
and we follow the commonly used solution by replacing
$\log(\adist_{\params}^{\afactor}(\aoutput))$ with
$-\log(1-\adist_{\params}^{\afactor}(\aoutput))$:
\begin{equation}
  \label{eq:lcons}
  \sum_{\afactor \in \focusperm}
  \frac{-1}{\wmc}
  \sum_{\aoutput: \indicator{\aoutput}=0} \adist_{\params}^{\afactor}(\aoutput) \nabla_{\params} \log (1- \adist_{\params}^{\afactor}(\aoutput))
\end{equation}
The replacement does not alter the monotonicity of the loss, but does
flip the monotonicity of the gradient; the higher the probability of
an inconsistent assignment, the greater the corresponding gradient.

Eq.~\ref{eq:lcons} can be approximated with sampled assignments.  Let
$S^{\afactor}$ refer to $l$ output assignments sampled from $p_{\params}^{\afactor}$ and
$S^{\afactor}_+$ ($S^{\afactor}_-$) refer to the consistent
(inconsistent) assignments in $S^{\afactor}$.  Then, we can
approximate the gradient in Eq.~\ref{eq:lcons} as follows:

\begin{equation}
  \label{eq:lcons_sampled}
  \sum_{\afactor \in \focusperm}
  \frac{-1}{|S^{\afactor}_+|}
  \sum_{\aoutput \in S^{\afactor}_-}
  \nabla_{\params} \log (1- \adist_{\params}^{\afactor}(\aoutput))
\end{equation}

\subsubsection{Libra Loss}

Our second consistency objective is the Libra loss~\cite{libra}
designed to specifically avoid the sgd-bias:
\begin{align*}
  & \libraloss = 
  \sum_{\afactor \in \focusperm}
  \left(
  \log \sum_{\aoutput \in S^{\afactor}_-} \adist_{\params}^{\afactor}(\aoutput)
  - \sum_{\aoutput \in S^{\afactor}_+} \frac{\log \adist_{\params}^{\afactor}(\aoutput)}{|S^{\afactor}_+|}  
  \right)
\end{align*}
In each update step this loss aims to increase the joint probability
of the consistent outputs while also preserving the probability ratios
among allowed labels.  Assuming that we can compute the probabilities
of all consistent outputs, \citet{libra} shows that the probability
ratios are preserved exactly in a single layer neural model.
Empirical evidence further suggests that the ratios only change
moderately when using more complex architectures.  Note that the Libra
loss does not address the sampling-bias.

\subsection{Alignment Loss}

The final desideratum states that all focus distributions should be
aligned so that they approximately represent the same distribution.
It is enforced by minimizing the pairwise KL divergence between all
different focus distributions $\afactor_1$, $\afactor_2$.
\begin{equation}
  \label{eq:kl}
  KL(\adist_{\params}^{\afactor_1} \mid\mid \adist_{\params}^{\afactor_2}).
\end{equation}
To derive a sample-based loss function that estimates the KL
objective, we rewrite the gradient as an expectation in the following
theorem.

\begin{theorem}
  \label{thm:alignment}
  The gradient of Eq.~\ref{eq:kl} is      
  \begin{align}
    \expectation{\aoutput \sim \adist_{\params}^{\afactor_1}}{\log \frac{\adist_{\params}^{\afactor_1}(\aoutput)}{\adist_{\params}^{\afactor_2}(\aoutput)} \nabla_{\params} \log \adist_{\params}^{\afactor_1}(\aoutput) - \nabla_{\params} \log \adist_{\params}^{\afactor_2}(\aoutput)} \label{eq:kl_expectation}
  \end{align}
\end{theorem}
See App.~\ref{app:alignment} for the proof. Theorem~\ref{thm:alignment} yields a simplified gradient formula
which is an expectation that can be approximated unbiasedly using
Monte Carlo sampling:
\begin{align*}
  &  \frac{1}{l} \sum_{\aoutput \in S^{\afactor_1}} \left( 
    \log \frac{\adist_{\params}^{\afactor_1}(\aoutput)}{\adist_{\params}^{\afactor_2}(\aoutput)} \nabla_{\params} \log \adist_{\params}^{\afactor_1}(\aoutput) - \nabla_{\params} \log \adist_{\params}^{\afactor_2}(\aoutput)
    \right)
\end{align*}
%
%

\subsection{Computational Cost}
Computing $\suploss$ given $\outputvar_I = \aoutput_I$ requires
$|I|$ evaluations of $\m$. For the other two losses, we first need to
obtain $l |\focusperm|$ full output assignments via sampling, which
requires $l |\focusperm| \outputdim$ invocations of $\m$. Afterwards, computing the probability of all
samples according to all focus factorizations requires another
$l |\focusperm|^2 \outputdim$ invocations. The total cost is $O(l
|\focusperm|^2 \outputdim)$. Note, however, that computation can be
parallelized across training pairs and across focus
distributions.
As a result, parallelized loss computation for a batch of
samples requires $O(\outputdim)$ steps.
The described Monte Carlo approximations potentially require a large
number of samples from the focus distributions leading to a memory
bottleneck.
We greatly reduce the sampling requirement by using beam
search, see App.~\ref{app:beamsearch}.
Measured training and inference costs are reported in
App.~\ref{app:cost}.

\section{Experiments}
\label{sec:experiments}

We conduct three experiments, in order to 1) demonstrate the benefit
of joint neural parametrization of all focus factorizations; 2) show
that \df can outperform other approximate techniques on a standard
NeSy benchmark that is infeasible with exact inference methods and 3)
highlight the reasoning-shortcut awareness of \df in a more
challenging multi-label autonomous-driving task. Details about
hyperparameters are given in App.~\ref{app:hyper}. All experiments
show means and standard deviations based on 10 runs. In the tables,
best results are in \textbf{bold} and values that are not
statistically different from the best based on the two-sided Welch
t-test are \underline{underlined}. See App.~\ref{app:pvalue} for
p-values.  Additional experiments and ablations are given in
App.~\ref{app:additional}.

\subsection{Joint Parametrization of CPFs}
\begin{figure}[htb]
  \centering
  \includegraphics[width=0.49\linewidth]{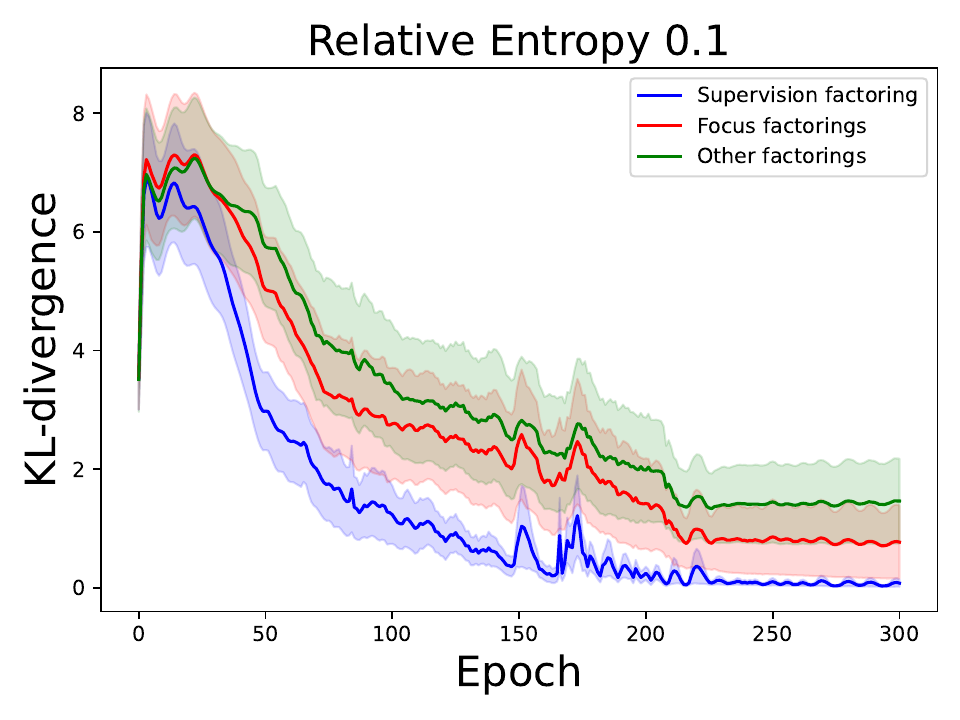}
  \includegraphics[width=0.49\linewidth]{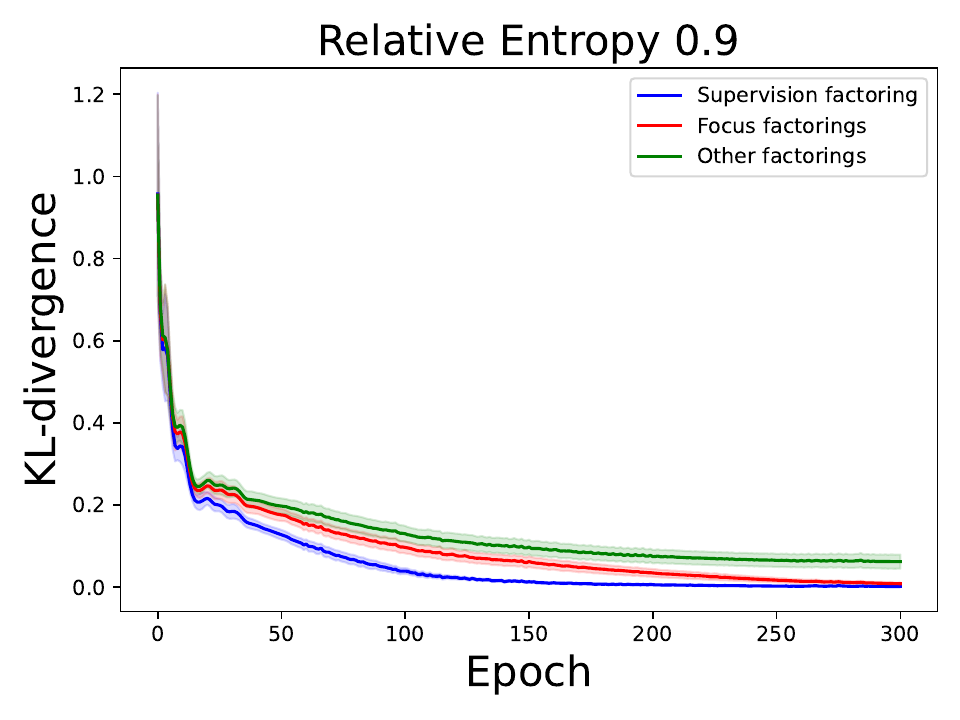}
  \caption{Training on a random target distribution over four binary
    variables given a fixed subsymbolic input. We report the KL divergence
    from the target to the supervision factorization (blue), the average of
    the focus factorizations (red), and the average of the remaining
    factorizations (green). \textbf{Left}: target with low relative entropy (0.1).
    \textbf{Right}: target with high relative entropy (0.9).}
  \label{fig:mini}  
\end{figure}

This experiment tests whether the supervision and alignment losses bring
the focus distributions close to the target, and whether alignment
transfers to the remaining, untrained factorizations.
We use a synthetic setup with a fixed subsymbolic input, four binary
output variables, and a randomly generated target distribution. We
randomly permute the $4! = 24$ factorizations, designate the first as the
supervision factorization, and use the first six as focus factorizations;
the remaining factorizations are not directly optimized.
Because the state space is small, we can compute the exact
KL divergence between the target and the distribution induced by each
factorization throughout training. Fig.~\ref{fig:mini} shows these
divergences for targets with low and high relative entropy. Focus
factorizations converge closely to the target, while the remaining
untrained factorizations also improve, although to a lesser extent.
This result indicates that joint parametrization with a shared neural
estimator enables transfer across factorizations. Additional results are
provided in App.~\ref{app:mini}.

\subsection{Scaling beyond Exact Inference -- Sudoku}
We use the visual Sudoku benchmark~\cite{visual_sudoku} to evaluate
whether \df scales to settings where exact inference is
computationally infeasible. The input is a grid of MNIST images, and
the task is to predict whether the grid forms a valid Sudoku
solution. For a grid of size $k \times k$, we use $k^2+1$ symbolic
variables: $\{\outputvarscalar_i \mid 1 \leq i \leq k^2+1\}$.  The
first $k^2$ variables represent the digits in the grid cells, while
the final variable indicates whether the grid is
consistent. Background knowledge encodes the Sudoku rules: the same
digit cannot occur twice in any row, column, or subgrid. We use two
focus factorizations: \emph{direct} factorization starts with the
digits and then predicts the query, while \emph{supervision}
factorization is its reverse. See App.~\ref{app:focusfactorizations}
for details.

We follow the learning architecture, data splits and protocol
of~\citet{anesy,deepsoftlog}. We tune hyperparameters on the 11th
validation split and report mean accuracy and standard deviation over
the remaining 10 splits in Table~\ref{tab:sudoku}. \df improves upon
prior methods and achieves a new best result on $9\times9$ Sudoku.
Interestingly, the direct factorization fails to improve upon the
supervision factorization, despite the fact that in the direct
factorization, we only predict the digits and then compute the query
symbolically.  We attribute this to compounding errors: the model must
make many digit-level predictions, so even a low per-digit error rate
can substantially reduce the probability that the entire $9\times9$
grid is classified correctly.
\begin{table}[htb]
  \centering
  \begin{tabular}{l r r}
    \textbf{Method} & $4 \times 4$ & $9 \times 9$ \\
    \toprule
    CNN & $51.5^* \pm 3.34$ & $51.2^* \pm 2.20$ \\
    NeuPSL & $89.7^* \pm 2.20$ & $51.5^* \pm 1.37$ \\
    A-NeSI & $89.8^* \pm 2.08$ & $62.3^* \pm 2.20$ \\
    DeepSoftLog & $\underline{94.2}^* \pm 1.84$ & $\underline{65.0}^* \pm 1.94$ \\
    \midrule
    $DF_{Inc}$ (\textbf{s}) & $\mathbf{95.35} \pm 1.52$ & $63.10 \pm 3.51$ \\
    $DF_{Inc}$ (\textbf{d}) & $\mathbf{95.35} \pm 1.52$ & $60.30 \pm 2.69$ \\
    $DF_{Lib}$ (\textbf{s}) & $\underline{94.75} \pm 1.60$ & $\mathbf{67.30} \pm 3.30$ \\
    $DF_{Lib}$ (\textbf{d}) & $\underline{94.80} \pm 1.63$ & $\underline{67.00} \pm 4.25$ \\
  \end{tabular}
  \caption{Accuracy on visual Sudoku. Results marked with an asterisk
    ($^*$) are taken from \citet{deepsoftlog}. For \df, we report both
    consistency-loss variants, $\inconsloss$ ($DF_{Inc}$) and
    $\libraloss$ ($DF_{Lib}$), using the supervision (\textbf{s}) and
    direct (\textbf{d}) factorizations.
  }
  \label{tab:sudoku}
\end{table}

To assess the effect of joint parametrization, we repeat the $4\times4$
experiment with separate neural parameters for each factorization
(App.~\ref{app:separate_models}). With separate models of the same
size, training fails on about half of the splits and mean accuracy
drops to approximately $70\%$. With smaller separate models that match
the parameter count of the shared model, the drop is much smaller.
Sharing parameters thus makes training more stable and, at equal
parameter count, gives a modest gain in accuracy.

\subsection{Reasoning Shortcut Awareness -- BDD}

We evaluate \df on BDD-OIA~\cite{bdd_oia_benchmark}, a multi-label
autonomous-driving task from the RSBench NeSy benchmark suite
\cite{rsbench}. Given a street-scene image, the model predicts four
safe actions based on 21 potentially present objects. These variables
form a 25-variable symbolic output space conditioned on the
image. Only action labels are observed during training; the object
variables are latent.  The background knowledge specifies a
deterministic mapping from object assignments to actions, but this
mapping is not invertible: multiple object configurations can produce
the same actions.  For instance, the action ``stop'' can be caused by
a red light or a crossing pedestrian.  Consequently, action
supervision alone permits reasoning shortcuts and does not uniquely
identify the objects.

Following the setup in \citet{nesy_diffusion}, with the same RSBench
features and data splits, we compare \df with PNP, an exact
probabilistic neurosymbolic predictor that assumes independent objects;
BEARS, an ensemble of PNP predictors designed to reduce reasoning
shortcuts; and NeSyDM, a NeSy diffusion model that captures
local dependencies among objects. We report mean F1 for actions
($mF1_y$), mean F1 for objects ($mF1_c$), and Expected Calibration Error
for objects ($ECE_c$). Lower $ECE_c$ indicates better calibration and
less overconfident prediction of objects that cannot be identified from
the action labels.

To test the expressive setting, we use a fully connected Bayesian
network over the 25 output variables with two focus factorizations:
\emph{direct} factorization starts with the object variables and then
predicts the actions, while \emph{supervision} factorization is its
reverse (see App.~\ref{app:focusfactorizations}). Table~\ref{tab:bdd}
shows that \df achieves substantially higher object-prediction
performance than the baselines, indicating that it can learn
dependencies among output variables despite the absence of object
supervision. The two consistency losses exhibit different calibration
behavior. Inconsistency loss produces less calibrated and more
overconfident object predictions, whereas Libra loss explicitly
balances alternative explanations. The latter achieves the best
overall performance, including the lowest reported $ECE_c$ and the
highest object/action F1.

These results show awareness of reasoning shortcuts, not
their removal: action labels cannot identify the correct objects, and
a more expressive model does not change this. Background knowledge
restricts the object assignments to those that are consistent with the
observed actions. An expressive model can spread its probability mass
over exactly these explanations, whereas a model with independent
objects must either commit to one of them or also cover inconsistent
assignments.

%
\begin{table}[htb]
  \centering
  \setlength{\tabcolsep}{3pt}
  \begin{tabular}{l c c c}
    \textbf{Method} & $mF1_y \uparrow$ & $mF1_c \uparrow$ & $ECE_c \downarrow$ \\
    \toprule
    PNP & $\underline{63.71}^* \pm 1.50$ & $10.41^* \pm 1.90$ & $38.89^* \pm 1.34$ \\
    BEARS & $60.80^* \pm 0.11$ & $19.25^* \pm 0.16$ & $16.00^* \pm 0.20$ \\
    NeSyDM & $61.67^* \pm 0.32$ & $18.50^* \pm 0.21$ & $18.86^* \pm 1.75$ \\
    \midrule
    $DF_{Inc}$ (\textbf{s}) & $61.17 \pm 4.25$ & $\underline{25.87} \pm 1.95$ &  \\
    $DF_{Inc}$ (\textbf{d}) & $58.62 \pm 5.31$ & $\underline{26.36} \pm 1.80$ & $22.25 \pm 9.03$ \\
    $DF_{Lib}$ (\textbf{s}) & $\mathbf{65.12} \pm 1.52$ & $\underline{26.61} \pm 2.16$ & \\
    $DF_{Lib}$ (\textbf{d}) & $\underline{64.50} \pm 1.62$ & $\mathbf{27.18} \pm 1.82$ & $\mathbf{8.12} \pm 2.62$ \\
  \end{tabular}
  \caption{Comparing PNP, BEARS, NeSyDM and \df on BDD-OIA. Results marked with an
    asterisk ($^*$) are taken from \citet{nesy_diffusion}.  For
    \df, we show results for both variants of the consistency loss --
    $\inconsloss$ ($DF_{Inc}$) and $\libraloss$ ($DF_{Lib}$) -- and
    also using both supervision (\textbf{s}) and direct (\textbf{d})
    factorizations.
    $ECE_c$ is evaluated only for the direct
    factorization.}
  \label{tab:bdd}
\end{table}

\section{Conclusion}
\label{sec:conclusion}

In conclusion, we introduced \df, a neurosymbolic framework based on
three ideas. First, \df represents neurosymbolic inference as
probabilistic reasoning in a multivariate joint distribution modeled
by Bayesian networks, allowing background knowledge to be expressed
through conditional probabilities and independencies. Second, rather
than searching for a single factorization, \df jointly trains multiple
factorizations that approximately represent the same target
distribution. This provides computational flexibility: challenging
inference problems can be decomposed into inexpensive inference steps
using an alternative factorization and alignment between
factorizations. The framework also supports multiple queries and
training examples that are supervised on different output
variables. Third, \df uses a shared neural estimator to parametrize
the conditional probabilities across all factorizations, enabling
transfer between related prediction tasks.

Our paper proposed a training objective that combines a supervision
term, a background-knowledge term, and a factorization-alignment term.
Experiments show that \df can solve neurosymbolic tasks that are
infeasible for exact methods and achieves competitive performance with
state-of-the-art approximate neurosymbolic methods on both query and
hidden-concept prediction.

Several limitations remain. The training objectives require sampling,
and the memory needed for representative samples may grow with the
number of variables and the complexity of the background knowledge.
Beam search reduces this requirement but introduces additional bias.
Moreover, \df currently assumes categorical output variables, and
extending it to continuous variables is nontrivial. Existing NeSy
benchmarks have a single query, so our experiments evaluate the benefit
of multiple factorizations for multiple queries only partially. Finally,
while \df can adapt to new queries, introducing a new variable requires
retraining the entire system.

\section*{Acknowledgments}
ZZ, LD and AS were funded by the European Research Council grant
DeepLog, 101142702.  LDS was supported by the Internal Funds KU Leuven
(project PDMT2/25/057) and by a junior postdoctoral fellowship of the
Research Foundation - Flanders (FWO) under grant agreement
No. 12A6027N.  ZZ was also supported by the 2026-4.1.1-MISSZI\'{O}K
funding scheme.

\bibliography{nesy}

@inproceedings{adaptive_parallel_decoding,
 author = {Israel, Daniel and Van den Broeck, Guy and Grover, Aditya},
 booktitle = {Advances in Neural Information Processing Systems},
 editor = {D. Belgrave and C. Zhang and H. Lin and R. Pascanu and P. Koniusz and M. Ghassemi and N. Chen},
 pages = {52870--52888},
 publisher = {Curran Associates, Inc.},
 title = {Accelerating Diffusion LLMs via Adaptive Parallel Decoding},
 url = {https://proceedings.neurips.cc/paper_files/paper/2025/file/4c7d31b2da05a17f15101db5b37a1e24-Paper-Conference.pdf},
 volume = {38},
 year = {2025}
}

@inproceedings{dLLM_llada,
title={Large Language Diffusion Models},
author={Shen Nie and Fengqi Zhu and Zebin You and Xiaolu Zhang and Jingyang Ou and Jun Hu and Jun Zhou and Yankai Lin and Ji-Rong Wen and Chongxuan Li},
booktitle={Advances in Neural Information Processing Systems},
volume={38},
pages={56354--56392},
year={2025}
}

@misc{dLLM_dream,
  author       = {Jiacheng Ye and
                  Zhihui Xie and
                  Lin Zheng and
                  Jiahui Gao and
                  Zirui Wu and
                  Xin Jiang and
                  Zhenguo Li and
                  Lingpeng Kong},
  title        = {Dream 7B: Diffusion Large Language Models},
  year         = {2025},
  eprint       = {2508.15487},
  archivePrefix = {arXiv}
}

@inproceedings{deepsoftlog,
 author = {Maene, Jaron and De Raedt, Luc},
 booktitle = {Advances in Neural Information Processing Systems},
 editor = {A. Oh and T. Naumann and A. Globerson and K. Saenko and M. Hardt and S. Levine},
 pages = {60804--60820},
 publisher = {Curran Associates, Inc.},
 title = {Soft-Unification in Deep Probabilistic Logic},
 url = {https://proceedings.neurips.cc/paper_files/paper/2023/file/bf215fa7fe70a38c5e967e59c44a99d0-Paper-Conference.pdf},
 volume = {36},
 year = {2023}
}

@InProceedings{bears,
  title = 	 {BEARS Make Neuro-Symbolic Models Aware of their Reasoning Shortcuts},
  author =       {Marconato, Emanuele and Bortolotti, Samuele and van Krieken, Emile and Vergari, Antonio and Passerini, Andrea and Teso, Stefano},
  booktitle = 	 {Proceedings of the Fortieth Conference on Uncertainty in Artificial Intelligence},
  pages = 	 {2399--2433},
  year = 	 {2024},
  editor = 	 {Kiyavash, Negar and Mooij, Joris M.},
  volume = 	 {244},
  series = 	 {Proceedings of Machine Learning Research},
  month = 	 {15--19 Jul},
  publisher =    {PMLR},
  url = 	 {https://proceedings.mlr.press/v244/marconato24a.html}
}

@inproceedings{gan,
 author = {Goodfellow, Ian J. and Pouget-Abadie, Jean and Mirza, Mehdi and Xu, Bing and Warde-Farley, David and Ozair, Sherjil and Courville, Aaron and Bengio, Yoshua},
 booktitle = {Advances in Neural Information Processing Systems},
 editor = {Z. Ghahramani and M. Welling and C. Cortes and N. Lawrence and K. Weinberger},
 pages = {2672--2680},
 publisher = {Curran Associates, Inc.},
 title = {Generative Adversarial Nets},
 url = {https://proceedings.neurips.cc/paper_files/paper/2014/file/f033ed80deb0234979a61f95710dbe25-Paper.pdf},
 volume = {27},
 year = {2014}
}

@InProceedings{bdd_oia_benchmark,
author = {Xu, Yiran and Yang, Xiaoyin and Gong, Lihang and Lin, Hsuan-Chu and Wu, Tz-Ying and Li, Yunsheng and Vasconcelos, Nuno},
title = {Explainable Object-Induced Action Decision for Autonomous Vehicles},
booktitle = {IEEE/CVF Conference on Computer Vision and Pattern Recognition (CVPR)},
pages = {9520--9529},
publisher = {IEEE},
year = {2020}}

@inproceedings{rsbench,
 author = {Bortolotti, Samuele and Marconato, Emanuele and Carraro, Tommaso and Morettin, Paolo and van Krieken, Emile and Vergari, Antonio and Teso, Stefano and Passerini, Andrea},
 booktitle = {Advances in Neural Information Processing Systems},
 doi = {10.52202/079017-3679},
 editor = {A. Globerson and L. Mackey and D. Belgrave and A. Fan and U. Paquet and J. Tomczak and C. Zhang},
 pages = {115861--115905},
 publisher = {Curran Associates, Inc.},
 title = {A Neuro-Symbolic Benchmark Suite for Concept Quality and Reasoning Shortcuts},
 url = {https://proceedings.neurips.cc/paper_files/paper/2024/file/d1d11bf8299334d354949ba8738e8301-Paper-Datasets_and_Benchmarks_Track.pdf},
 volume = {37},
 year = {2024}
}

@inproceedings{pcatlas,
  title={A Compositional Atlas of Tractable Circuit Operations for Probabilistic Inference},
  author={Vergari, Antonio and Choi, YooJung and Liu, Anji and Teso, Stefano and Van den Broeck, Guy},
  booktitle={Advances in Neural Information Processing Systems},
  volume={34},
  pages={13189--13201},
  publisher={Curran Associates, Inc.},
  year={2021}
}

@inproceedings{nesy_diffusion,
title={Neurosymbolic Diffusion Models},
author={Emile van Krieken and Pasquale Minervini and Edoardo Ponti and Antonio Vergari},
booktitle={Advances in Neural Information Processing Systems},
volume={38},
pages={150640--150682},
year={2025}
}

@inproceedings{pnc,
  author       = {Pedro Zuidberg Dos Martires},
  editor       = {Michael J. Wooldridge and
                  Jennifer G. Dy and
                  Sriraam Natarajan},
  title        = {Probabilistic Neural Circuits},
  booktitle    = {Thirty-Eighth {AAAI} Conference on Artificial Intelligence, {AAAI}
                  2024, Thirty-Sixth Conference on Innovative Applications of Artificial
                  Intelligence, {IAAI} 2024, Fourteenth Symposium on Educational Advances
                  in Artificial Intelligence, {EAAI} 2014, February 20-27, 2024, Vancouver,
                  Canada},
  pages        = {17280--17289},
  publisher    = {{AAAI} Press},
  year         = {2024},
  url          = {https://doi.org/10.1609/aaai.v38i15.29675},
  doi          = {10.1609/AAAI.V38I15.29675},
  bibsource    = {dblp computer science bibliography, https://dblp.org}
}

@inproceedings{anesy,
  author       = {Emile van Krieken and
                  Thiviyan Thanapalasingam and
                  Jakub M. Tomczak and
                  Frank van Harmelen and
                  Annette ten Teije},
  title        = {A-NeSI: {A} Scalable Approximate Method for Probabilistic Neurosymbolic
                  Inference},
  booktitle    = {Advances in Neural Information Processing Systems},
  volume       = {36},
  pages        = {24586--24609},
  publisher    = {Curran Associates, Inc.},
  year         = {2023}
}

@article{libra,
  author  = {Zsolt Zombori and Agapi Rissaki and Krist{{\'o}}f Szab{{\'o}} and Wolfgang Gatterbauer and Michael Benedikt},
  title   = {Towards Unbiased Exploration in Partial Label Learning},
  journal = {Journal of Machine Learning Research},
  year    = {2024},
  volume  = {25},
  number  = {412},
  pages   = {1--56},
  url     = {http://jmlr.org/papers/v25/23-0868.html}
}

@InProceedings{semantic_loss,
  title = 	 {A Semantic Loss Function for Deep Learning with Symbolic Knowledge},
  author =       {Xu, Jingyi and Zhang, Zilu and Friedman, Tal and Liang, Yitao and Van den Broeck, Guy},
  booktitle = 	 {Proceedings of the 35th International Conference on Machine Learning},
  pages = 	 {5502--5511},
  year = 	 {2018},
  editor = 	 {Dy, Jennifer and Krause, Andreas},
  volume = 	 {80},
  series = 	 {Proceedings of Machine Learning Research},
  month = 	 {10--15 Jul},
  publisher =    {PMLR},
  url = 	 {https://proceedings.mlr.press/v80/xu18h.html}
}

@inproceedings{visual_sudoku,
    title = {Visual Sudoku Puzzle Classification: A Suite of Collective Neuro-Symbolic Tasks},
    author = {Eriq Augustine and Connor Pryor and Charles Dickens and Jay Pujara and William Yang Wang and Lise Getoor},
    booktitle = {Proceedings of the 16th International Workshop on Neural-Symbolic Learning and Reasoning (NeSy 2022)},
    series = {CEUR Workshop Proceedings},
    volume = {3212},
    pages = {15--29},
    publisher = {CEUR-WS.org},
    year = {2022},
}

@inproceedings{independenceassumption,
author = {Van Krieken, Emile and Minervini, Pasquale and Ponti, Edoardo M. and Vergari, Antonio},
title = {On the Independence Assumption in Neurosymbolic Learning},
booktitle = {Proceedings of the 41st International Conference on Machine Learning},
series = {Proceedings of Machine Learning Research},
volume = {235},
pages = {49078--49097},
publisher = {PMLR},
year = {2024},
}

@article{deepproblog,
title = {{Neural probabilistic logic programming in DeepProbLog}},
journal = {Artificial Intelligence},
volume = {298},
pages = {103504},
year = {2021},
author = {Robin Manhaeve and Sebastijan Dumančić and Angelika Kimmig and Thomas Demeester and Luc {De Raedt}}
}

@inproceedings{deepstochlog,
  title={{D}eepstochlog: {N}eural stochastic logic programming},
  author={{W}inters, {T}homas and {M}arra, {G}iuseppe and {M}anhaeve, {R}obin and {D}e {R}aedt, {L}uc},
  booktitle={{P}roceedings of the {A}{A}{A}{I} Conference on {A}rtificial {I}ntelligence},
  volume={36},
  pages={10090--10100},
  year={2022}
}

@misc{deeplog,
  author       = {Vincent Derkinderen and Robin Manhaeve and Rik Adriaensen and Lucas Van Praet and Lennert De Smet and Giuseppe Marra and Luc De Raedt},
  title        = {The DeepLog Neurosymbolic Machine},
  year         = {2025},
  eprint       = {2508.13697},
  archivePrefix = {arXiv}
}

@inproceedings{neurasp,
  title={{N}eur{ASP}: {E}mbracing Neural Networks into Answer Set Programming},
  author={Yang, Zhun and Ishay, Adam and Lee, Joohyung},
  booktitle={Proceedings of the Twenty-Ninth International Joint Conference on Artificial Intelligence, {IJCAI-20}},
  pages={1755--1762},
  publisher={International Joint Conferences on Artificial Intelligence Organization},
  year={2020}
}

@inproceedings{scallop,
  title={{S}callop: {F}rom Probabilistic Deductive Databases to Scalable Differentiable Reasoning},
  author={Huang, Jiani and Li, Ziyang and Chen, Binghong and Samel, Karan and Naik, Mayur and Song, Le and Si, Xujie},
  booktitle={Advances in Neural Information Processing Systems},
  volume={34},
  pages={25134--25145},
  publisher={Curran Associates, Inc.},
  year={2021}
}

@inproceedings{aoarm,
  author = {Shih, Andy and Sadigh, Dorsa and Ermon, Stefano},
  title = {Training and Inference on Any-Order Autoregressive Models the Right Way},
  booktitle = {Advances in Neural Information Processing Systems},
  volume = {35},
  pages = {2762--2775},
  publisher = {Curran Associates, Inc.},
  year = {2022}
}

@misc{universal_marginalizer,
  author = {Laura Douglas and Iliyan Zarov and Konstantinos Gourgoulias and Chris Lucas and Chris Hart and Adam Baker and Maneesh Sahani and Yura Perov and Saurabh Johri},
  title = {A Universal Marginalizer for Amortized Inference in Generative Models},
  year = {2017},
  eprint = {1711.00695},
  archivePrefix = {arXiv}
}

\appendix

\section{Proof of Theorem~\ref{thm:alignment}}
\label{app:alignment}

We provide the proof of Theorem~\ref{thm:alignment}, which states that the
gradient of Eq.~\ref{eq:kl} is      
\begin{align*}
  \expectation{\aoutput \sim \adist_{\params}^{\afactor_1}}{\log \frac{\adist_{\params}^{\afactor_1}(\aoutput)}{\adist_{\params}^{\afactor_2}(\aoutput)} \nabla_{\params} \log \adist_{\params}^{\afactor_1}(\aoutput) - \nabla_{\params} \log \adist_{\params}^{\afactor_2}(\aoutput)}
\end{align*}

\begin{proof}
  The KL-divergence is defined as
  \begin{align}
    & KL(\adist_{\params}^{\afactor_1} \mid\mid \adist_{\params}^{\afactor_2}) \\
    & = \sum_{\aoutput} \adist_{\params}^{\afactor_1}(\aoutput) \log\left(\frac{\adist_{\params}^{\afactor_1}(\aoutput)}{\adist_{\params}^{\afactor_2}(\aoutput)}\right)  \\
    & = \sum_{\aoutput} \adist_{\params}^{\afactor_1}(\aoutput) \left( \log \adist_{\params}^{\afactor_1}(\aoutput) - \log \adist_{\params}^{\afactor_2}(\aoutput) \right),
  \end{align}
  and its gradient is
  \begin{align}
    \nabla_{\params} KL(\adist_{\params}^{\afactor_1} \mid\mid \adist_{\params}^{\afactor_2})
    & = \sum_{\aoutput} \nabla_{\params} \adist_{\params}^{\afactor_1}(\aoutput) \log \adist_{\params}^{\afactor_1}(\aoutput) \\
    & \quad - \sum_{\aoutput} \nabla_{\params} \adist_{\params}^{\afactor_1}(\aoutput) \log \adist_{\params}^{\afactor_2}(\aoutput) \\
    & \quad + \sum_{\aoutput} \nabla_{\params} \adist_{\params}^{\afactor_1}(\aoutput) \label{eq:kl_term_eliminated} \\
    & \quad - \sum_{\aoutput} \adist_{\params}^{\afactor_1}(\aoutput) \nabla_{\params} \log \adist_{\params}^{\afactor_2}(\aoutput).
  \end{align}
  We show that the third term is zero by swapping the $\sum$ and $\nabla$ operators:
  \begin{equation}
    \sum_{\aoutput} \nabla_{\params} \adist_{\params}^{\afactor_1}(\aoutput) = \nabla_{\params} \sum_{\aoutput} \adist_{\params}^{\afactor_1}(\aoutput) = \nabla_{\params} 1 = 0.
  \end{equation}
  In the first two terms, we rewrite the gradient $\nabla_{\params} \adist_{\params}^{\afactor_1}(\aoutput)$ as $\adist_{\params}^{\afactor_1}(\aoutput) \nabla_{\params} \log \adist_{\params}^{\afactor_1}(\aoutput)$ to obtain
  \begin{align}
    & \nabla_{\params} KL(\adist_{\params}^{\afactor_1} \mid\mid \adist_{\params}^{\afactor_2}) \\
    & = \sum_{\aoutput} \adist_{\params}^{\afactor_1}(\aoutput) \nabla_{\params} \log \adist_{\params}^{\afactor_1}(\aoutput) \log \adist_{\params}^{\afactor_1}(\aoutput) \\
    & \quad - \sum_{\aoutput} \adist_{\params}^{\afactor_1}(\aoutput) \nabla_{\params} \log \adist_{\params}^{\afactor_1}(\aoutput) \log \adist_{\params}^{\afactor_2}(\aoutput) \\
    & \quad - \sum_{\aoutput} \adist_{\params}^{\afactor_1}(\aoutput) \nabla_{\params} \log \adist_{\params}^{\afactor_2}(\aoutput).
  \end{align}
  After rearranging, we obtain the gradient formula
  \begin{align*}
    & \sum_{\aoutput}  \adist_{\params}^{\afactor_1}(\aoutput) \left[ \log \frac{\adist_{\params}^{\afactor_1}(\aoutput)}{\adist_{\params}^{\afactor_2}(\aoutput)} \nabla_{\params} \log \adist_{\params}^{\afactor_1}(\aoutput) - \nabla_{\params} \log \adist_{\params}^{\afactor_2}(\aoutput) \right] \\
    & = \expectation{\aoutput \sim \adist_{\params}^{\afactor_1}}{\log \frac{\adist_{\params}^{\afactor_1}(\aoutput)}{\adist_{\params}^{\afactor_2}(\aoutput)} \nabla_{\params} \log \adist_{\params}^{\afactor_1}(\aoutput) - \nabla_{\params} \log \adist_{\params}^{\afactor_2}(\aoutput)}
  \end{align*}
  
  This concludes the proof.
\end{proof}

\section{Accelerated Sampling with Beam Search}
\label{app:beamsearch}

We introduced our consistency and alignment objectives in Sect.~\ref{sec:training} that are based on sampling from the focus distributions.
In practice, the given Monte Carlo approximations potentially require a large
number of samples from the focus distributions, as they have to estimate
the probability of samples from their frequencies. However, in our case
the focus distributions are Bayesian networks and we can explicitly
compute the probability of any output assignment. We exploit this to
increase the sample efficiency of our method by using beam search to
obtain likely assignments and then explicitly computing their
probabilities.

For each training pair $(\ainput, \outputvar_I = \aoutput_I)$, we use
beam search to obtain $l$ high-probability output assignments from
each focus distribution, resulting in sets $\{B^{\afactor} \mid
\afactor \in \focusperm\}$ that we refer to as \emph{beam
assignments}. As before, we split them into consistent
($B_{+}^{\afactor}$) and inconsistent ($B_{-}^{\afactor}$) assignments,
i.e., $B^{\afactor} = B_{+}^{\afactor} \cup B_{-}^{\afactor}$.
We now rewrite the consistency and alignment loss functions.

For the inconsistency loss, we replace the gradient estimation in Eq.~\ref{eq:lcons_sampled} with

\begin{equation}
  \label{eq:lcons_sampled2}
  \sum_{\afactor \in \focusperm}
  \frac{-1}{\sum_{\aoutput \in B_{+}^{\afactor}} \adist_{\params}^{\afactor}(\aoutput)}
  \sum_{\aoutput \in B_{-}^{\afactor}} \adist_{\params}^{\afactor}(\aoutput) \nabla_{\params} \log (1- \adist_{\params}^{\afactor}(\aoutput))
\end{equation}

We can construct a loss function that has the gradient specified in
Eq.~\ref{eq:lcons_sampled2} by using the \emph{stop gradient} function
$sg$ that prevents the optimizer from propagating gradients through
the function argument. Our final loss function is:

\begin{align*}
  \inconsloss
  = & - \sum_{\afactor \in \focusperm}
  \frac{\sum_{\aoutput \in B_{-}^{\afactor}} sg(\adist_{\params}^{\afactor}(\aoutput)) \log(1- \adist_{\params}^{\afactor}(\aoutput))}
       {sg\left( \sum_{\aoutput \in B_{+}^{\afactor}} \adist_{\params}^{\afactor}(\aoutput) \right)}.
\end{align*}

For the Libra loss, we replace the sample set with the beam assignments and
treat all probability mass outside the consistent beam assignments as
inconsistent:

\begin{align*}
  & \libraloss =  \\
  & \sum_{\afactor \in \focusperm}
  \left(
  \frac{- \sum_{\aoutput \in B_{+}^{\afactor}} \log \adist_{\params}^{\afactor}(\aoutput)}{|B_{+}^{\afactor}|}
  + \log \Big( 1 - \sum_{\aoutput \in B_{+}^{\afactor}} \adist_{\params}^{\afactor}(\aoutput) \Big)
  \right)
\end{align*}

For the alignment loss, the gradient estimation based on beam assignments becomes:

\begin{align*}
  & \sum_{\aoutput \in B^{\afactor_1}} \frac{\adist_{\params}^{\afactor_1}(\aoutput)}{\sum_{\aoutput' \in B^{\afactor_1}} \adist_{\params}^{\afactor_1}(\aoutput')} \\
  & \cdot \left(
    \log \frac{\adist_{\params}^{\afactor_1}(\aoutput)}{\adist_{\params}^{\afactor_2}(\aoutput)} \nabla_{\params} \log \adist_{\params}^{\afactor_1}(\aoutput) - \nabla_{\params} \log \adist_{\params}^{\afactor_2}(\aoutput)
    \right)
\end{align*}

And the corresponding final loss function, aggregated for all focus factorization pairs, again using the stop gradient function $sg$:

\begin{align*}
  \aligloss = & \sum_{\afactor_1 \neq \afactor_2}
  \sum_{\aoutput \in B^{\afactor_1}} sg\left(\frac{\adist_{\params}^{\afactor_1}(\aoutput)}{\sum_{\aoutput' \in B^{\afactor_1}} \adist_{\params}^{\afactor_1}(\aoutput')}\right) \\
  & \cdot \left( 
    sg\left( \log \frac{\adist_{\params}^{\afactor_1}(\aoutput)}{\adist_{\params}^{\afactor_2}(\aoutput)}\right) \log \adist_{\params}^{\afactor_1}(\aoutput) - \log \adist_{\params}^{\afactor_2}(\aoutput)
    \right).
\end{align*}

Here $B^{\afactor_1}$ is obtained with consistent sampling: at each
step of the beam search, consistent assignments are preferred and
inconsistent ones are kept only when there are not enough consistent
ones to fill the beam. All assignments in $B^{\afactor_1}$ contribute
to the loss.

This estimation is closer to an $l$-best approximation and it would be
identical if beam search could exactly recover the $l$ most probable
assignments.  The estimation is no longer unbiased when
$B^{\afactor_1}$ does not contain all output assignments.  However,
the bias gets smaller as $B^{\afactor_1}$ covers more of the
probability mass, and the estimation works well in practice.

\section{Additional Plots Showing the Alignment Between Learned Factorizations and the Target}
\label{app:mini}

\begin{figure}[htb]
  \centering
  \includegraphics[width=0.49\linewidth]{images/mini1_kl.pdf}
  \includegraphics[width=0.49\linewidth]{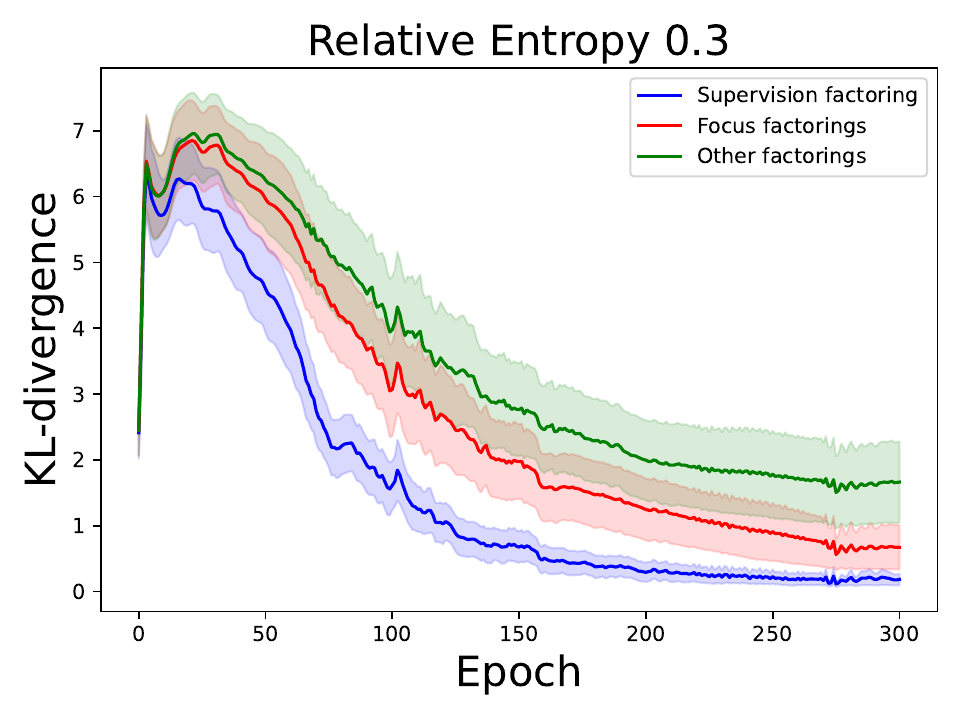}
  \includegraphics[width=0.49\linewidth]{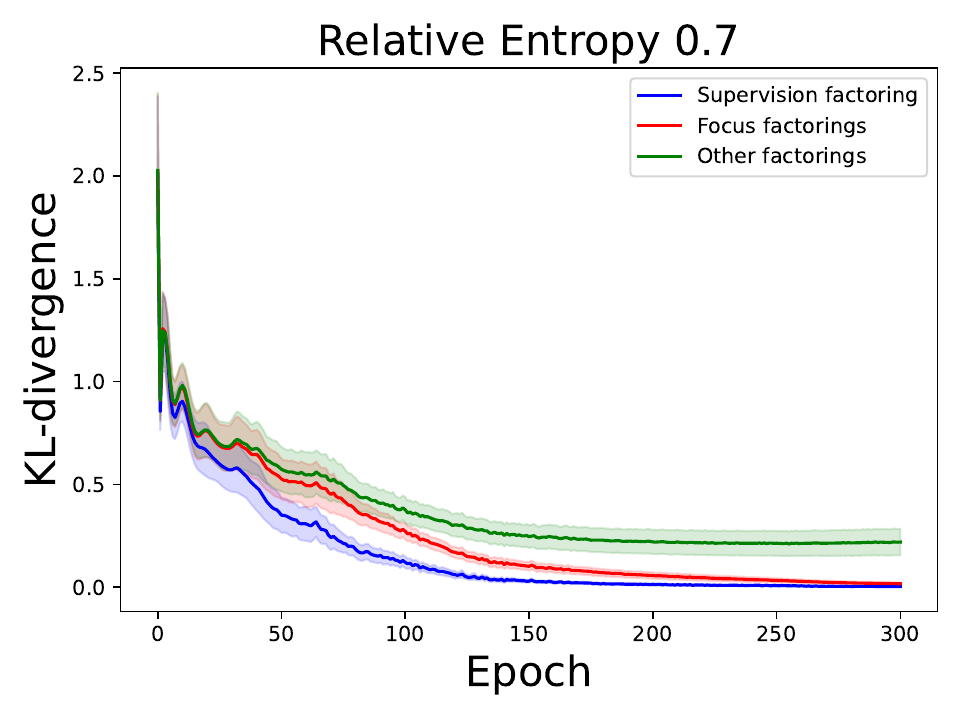}
  \includegraphics[width=0.49\linewidth]{images/mini5_kl.pdf}
  \caption{We train to predict a random target distribution over $4$
    binary variables from a single fixed subsymbolic input. We compare
    the KL-divergence from the target to the supervision factorization
    (blue line), to the average of $6$ focus factorizations (red line)
    and to the average of all remaining $18$ factorizations (green line). Different
    plots show targets with different relative entropies.}
  \label{fig:mini2}  
\end{figure}

\begin{figure}[htb]
  \centering
  \includegraphics[width=0.49\linewidth]{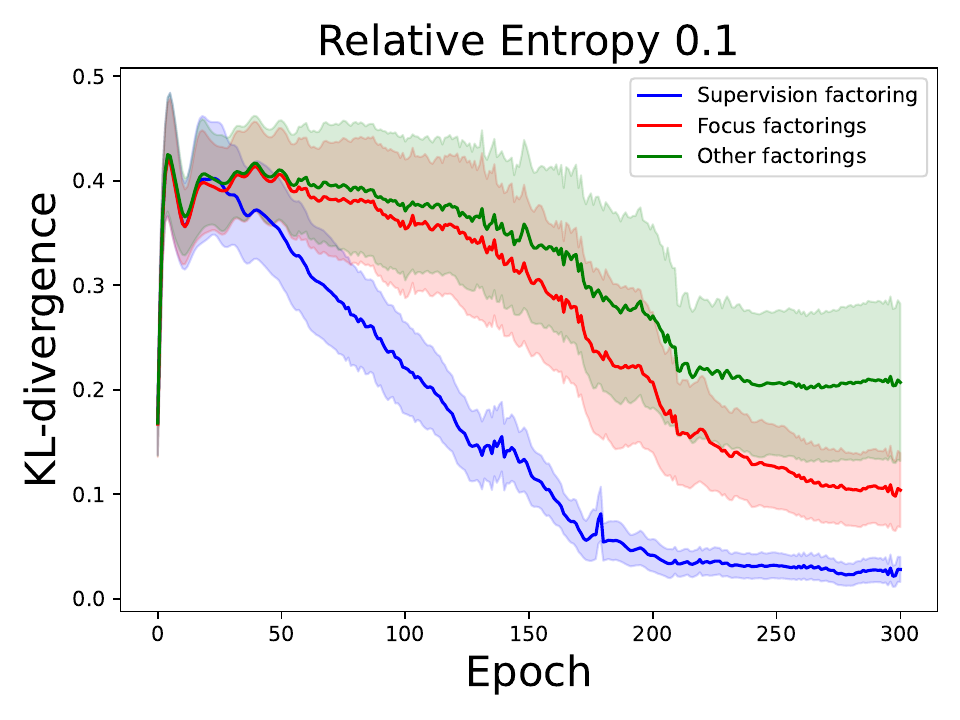}
  \includegraphics[width=0.49\linewidth]{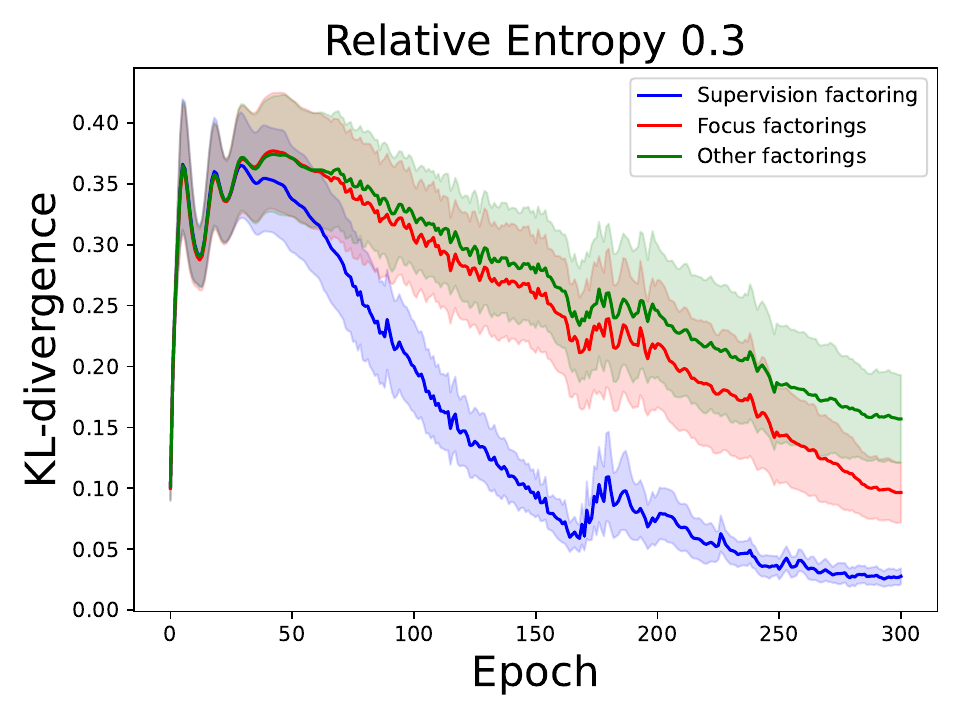}
  
  \includegraphics[width=0.49\linewidth]{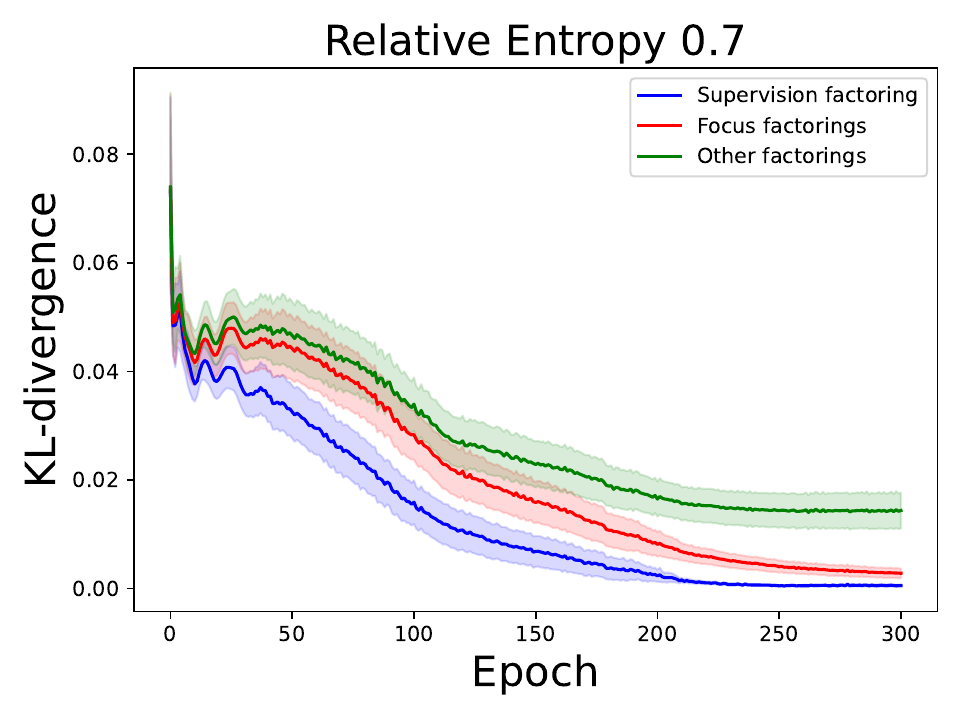}
  \includegraphics[width=0.49\linewidth]{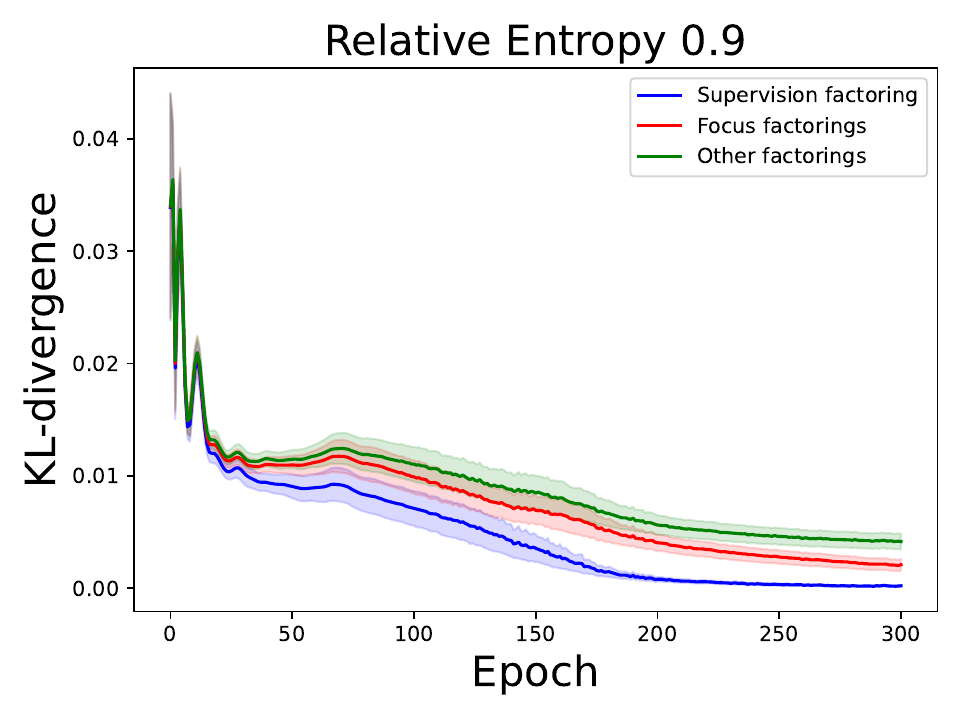}
  \caption{We train to predict a random target distribution over $5$
    binary variables from a single fixed subsymbolic input. We compare
    the KL-divergence from the target to the supervision factorization
    (blue line), to the average of $6$ focus factorizations (red line)
    and to the average of $10$ factorizations that are randomly
    selected from the remaining $114$ factorizations (green line). Different plots
    show targets with different relative entropies.}
  \label{fig:mini3}
\end{figure}

We provide additional plots for the experiment
described in Sect.~\ref{sec:experiments} that shows the alignment
between learned factorizations. Fig.~\ref{fig:mini2} shows alignment
with 4 output variables, 6 explicitly aligned focus factorizations and
the remaining $18$ factorizations left untrained. We provide plots for
different relative entropy values of the target
distribution. Fig.~\ref{fig:mini3} repeats the same experiment for 5
output variables, with the additional change that we randomly sample
10 out of the $114$ untrained factorizations and report alignment on
them.

\section{Comparison with Related Approaches}
\label{app:method_comparison}

Table~\ref{tab:comparison} compares \df with the approaches discussed
in Sect.~\ref{sec:related} along three dimensions: whether a new
conditional query can be answered without recompiling or retraining,
whether background knowledge is used, and whether the distributions
induced by different variable orderings are aligned.

\begin{table}[htb]
  \centering
  \setlength{\tabcolsep}{3pt}
  \begin{tabular}{l c c c}
    \textbf{Method} & New query & Background & Aligned \\
    \toprule
    DeepProbLog & recompile & yes & -- \\
    NeurASP & recompile & yes & -- \\
    A-NeSI & retrain & sampling only & -- \\
    NeSyDM & retrain & yes & -- \\
    dLLMs, AO-ARMs & yes & no & no \\
    \df & yes & yes & yes \\
  \end{tabular}
  \caption{Comparison of \df with related approaches. \emph{New query}:
    what is needed to answer a new conditional query. \emph{Background}:
    whether background knowledge is used. \emph{Aligned}: whether the
    distributions induced by different orderings are explicitly aligned.}
  \label{tab:comparison}
\end{table}

\section{Separate Parameters for Each Focus Factorization}
\label{app:separate_models}
To evaluate the benefit of joint parametrization, we provide an ablation
and repeat the $4\times 4$ Sudoku experiment presented in
Sect.~\ref{sec:experiments} with separate neural estimators for each
focus factorization. More precisely, we keep a single shared image
extractor which calculates an image embedding and duplicate the masked
transformer that implements the conditional probability estimation.

\begin{table}[htb]
  \centering
  \setlength{\tabcolsep}{3pt}
  \begin{tabular}{l l c r}
    \textbf{Method} & \textbf{Param.} & \textbf{Epochs} & Sudoku $4 \times 4$ \\
    \toprule
    $DF_{Inc}$ & joint & 500 & $\mathbf{95.35} \pm 1.52$ \\
    $DF_{Lib}$ & joint & 500 & $94.80 \pm 1.63$ \\
    \midrule
    $DF_{Inc}$ & separate & 500 & $77.30 \pm 20.64$ \\
    $DF_{Lib}$ & separate & 500 & $67.10 \pm 20.54$ \\
    \midrule
    $DF_{Inc}$ & joint & 200 & $94.1 \pm 2.2$ \\
    $DF_{Inc}$ & separate & 200 & $71.5 \pm 20.5$ \\
    $DF_{Inc}$ & separate, matched & 200 & $91.5 \pm 3.8$ \\
  \end{tabular}
  \caption{Accuracy on visual Sudoku. We compare jointly parametrized
    \df with variants in which each focus factorization uses a different
    model. \emph{Separate}: each model has the size of the joint model.
    \emph{Separate, matched}: the separate models together have the same
    number of transformer parameters as the joint model. We show results
    for both variants of the consistency loss -- $\inconsloss$
    ($DF_{Inc}$) and $\libraloss$ ($DF_{Lib}$) -- for the direct factorization. The last three
    rows are trained for 200 epochs. We report means and standard
    deviations based on the provided 10 data splits.}
  \label{tab:sudoku_separate}
\end{table}

Table~\ref{tab:sudoku_separate} shows that separate models of the same
size as the joint model lead to a large drop in accuracy and increase
in standard deviation, with both training budgets. We find that in
around half of these experiments the test accuracy is not significantly
better than random guessing, despite consistently high training
accuracy.

These separate models together have twice as many transformer
parameters as the joint model. We therefore also train
capacity-matched separate models with the inconsistency loss
(embedding dimension 80 instead of 128, 493k transformer parameters in
the two models together compared to 499k in the joint model). The
smaller model size stabilizes learning, however, they still perform
weaker than the joint model trained on the same budget ($91.5$ vs
$94.1$). We conclude that, for the inconsistency loss, joint
parametrization makes training more stable and, at equal parameter
count, gives a modest gain in accuracy.

\section{Additional Experiments and Ablations}
\label{app:additional}

In this appendix we provide additional probing experiments that
deserve further investigation before drawing strong conclusions.
Unless stated otherwise, the Sudoku experiments of this section use
the inconsistency loss. To reduce the cost of the ablations, the $4
\times 4$ models are trained for 200 epochs instead of 500, on the
same 10 data splits. With this budget the full method reaches $94.1
\pm 2.2$ query accuracy, which is the reference value for all $4
\times 4$ ablations. The $9 \times 9$ ablations are trained for 500
epochs on the first data split only.

\subsection{The Importance of the Alignment Loss}

We present a set of experiments demonstrating the importance of the
alignment across different factorizations.  Table~\ref{tab:ablation}
shows the query accuracy on visual Sudoku when the alignment loss is
removed and when only the supervision factorization is trained. In
both cases the model stays at chance level.

\begin{table}[htb]
  \centering
  \begin{tabular}{l r r}
    \textbf{Variant} & $4 \times 4$ & $9 \times 9$ \\
    \toprule
    full method & $94.1 \pm 2.2$ & $63.5$ \\
    no alignment loss & $50.6 \pm 1.8$ & $50$ \\
    single factorization & $50.0 \pm 0.1$ & $50$ \\
  \end{tabular}
  \caption{Query accuracy on visual Sudoku without the alignment loss and
    with a single focus factorization. For $4 \times 4$ we report means
    and standard deviations over 10 splits, for $9 \times 9$ the result
    on the first split.}
  \label{tab:ablation}
\end{table}

On BDD-OIA with the Libra loss and without the alignment loss (a
single run), the action F1 still reaches $63\%$, i.e., the end-to-end
label accuracy is strong, but the object F1 does not improve ($17\%$
compared to $27\%$): the results suggest that the object variables are
learned through alignment.

On the synthetic task, the alignment loss brings the untrained
factorizations 3 to 9 times closer to the target in terms of KL
divergence. Using more focus factorizations also helps the untrained
ones: their KL divergence to the target is $0.37$ with
$|\focusperm| = 1$ and $0.12$ with $|\focusperm| = 6$. 

\subsection{Mixed Supervision}

To test training examples that are supervised on different output
variables, we repeat the $4 \times 4$ Sudoku experiment such that
$10\%$ of the training grids carry digit labels instead of the
validity label; these grids are supervised through the direct
factorization. The same model is trained on both kinds of labels and
reaches $93.8\%$ accuracy, compared to $94.1\%$ with validity labels
only. This experiment demonstrates that \df can naturally handle
different types of supervision.

\section{Computational Cost}
\label{app:cost}

Table~\ref{tab:cost} reports the cost of training and inference on a
single NVIDIA A100 GPU with 40 GB memory, with two focus
factorizations. From $4 \times 4$ to $9 \times 9$ Sudoku the number of
variables grows by a factor of $4.8$, while the time of a training
step and the peak memory grow by a factor of $11$. On the synthetic
task with beam width 16, a training step takes $0.02$, $0.05$,
$0.22$, $0.71$ and $2.73$ seconds for $|\focusperm| = 1, 2, 6, 12$
and $24$, respectively.

\begin{table}[htb]
  \centering
  \setlength{\tabcolsep}{3pt}
  \begin{tabular}{l r r r}
     & Sud $4 \times 4$ & Sud $9 \times 9$ & BDD-OIA \\
    \toprule
    variables & 17 & 82 & 25 \\
    parameters & 557k & 545k & 316k \\
    batch size & 5 & 5 & 50 \\
    beam width & 20 & 10 & 10 \\
    training step & 0.25 s & 2.8 s & 1.4 s \\
    peak memory & 2.6 GB & 29 GB & 27 GB \\
    epoch & 28--32 s & 169 s & 442--524 s \\
    training & 4 h & 23.5 h & 37--44 h \\
    epochs & 500 & 500 & 300 \\
    inference, query first & 0.06 ms & 1.1 ms & 0.01 ms \\
    inference, beam search & 1.0 ms & 13 ms & 1.1 ms \\
  \end{tabular}
  \caption{Computational cost of \df. \emph{Query first}: the
    factorization places the query first, so answering it takes one
    forward pass of the estimator. \emph{Beam search}: the query comes
    last, so answering it takes a beam search over all variables. The given inference times are per batch.}
  \label{tab:cost}
\end{table}

\subsection{Beam Search Bias and Beam Width}

Beam search misses unlikely assignments and therefore underestimates
the KL divergence in the alignment loss. On the synthetic task with 16
assignments and beam width 4, the estimate is on average $5\%$ too low
for a target with relative entropy $0.1$ and $48\%$ too low for
relative entropy $0.9$ ($25\%$ with beam width 8). On $4 \times 4$
Sudoku, reducing the training beam width from 20 to 5 makes learning
unreliable: the accuracy drops from $94 \pm 2$ to $67 \pm 19$ and
training fails on 5 of the 10 splits.

We found beam width to be a sensitive parameter that requires careful
tuning: too small width can result in poor loss estimation, while too
large width yields a memory bottleneck.

\section{Experiment Hyperparameters}
\label{app:hyper}

\df is implemented in Python, using the PyTorch tensor package.  All
conducted experiments used a single NVIDIA A100-SXM4-40GB GPU. The
execution time for the synthetic experiment was under one hour, for
the $4 \times 4$ grid Sudoku it was around 4 hours, for the $9 \times
9$ grid Sudoku it was under 24 hours and for the BDD experiments it
was between 37 and 44 hours.

The most important hyperparameters that required careful tuning were as follows:

\begin{itemize}
\item \texttt{weight decay}: This was important especially for the Sudoku experiments as the training sets are small and we used aggressive \texttt{weight decay} to avoid overfitting.
\item \texttt{batch size}: Similar to the \texttt{weight decay} parameter, \df benefitted from small \texttt{batch size} to avoid overfitting.
\item \texttt{learning rate}: In general, we found that high \texttt{learning rate} is helpful to avoid overfitting.
\item \texttt{alignment weight}: In the initial random estimator the factorizations are extremely well aligned: they all predict roughly uniform distributions. Too high \texttt{alignment weight} can prevent the model from learning from the supervision, while too low weight can prevent alignment.
\item \texttt{consistency weight}: Too high weight can force the model to concentrate early on some consistent but false output, while too small weight can prevent the model from learning from background knowledge.
\end{itemize}

The final hyperparameters of the experiments in Sect.~\ref{sec:experiments}
and of the 500-epoch experiments in App.~\ref{app:separate_models} are
given in configuration files in our public code repository, along with
a description of how to reproduce them.

\section{Focus Factorizations in the Experiments}
\label{app:focusfactorizations}
We describe the focus factorizations for the Sudoku and BDD-OIA
experiments. 

\subsection{Sudoku}
We use two factorizations.
The first is a \emph{direct factorization}, which starts with the
digits and ends with the query: $pa(\outputvarscalar_i) =
\{\inputvarscalar_i\}$ for $1 \leq i \leq k^2$ and
$pa(\outputvarscalar_{k^2+1}) = \{\outputvarscalar_1 \dots
\outputvarscalar_{k^2}\}$. The second is a \emph{supervision
factorization} which starts with the query variable and continues with
the digits: $pa(\outputvarscalar_{k^2+1}) = \{\inputvarscalar_1 \dots
\inputvarscalar_{k^2}\}$ and $pa(\outputvarscalar_i) =
\{\inputvarscalar_i, \outputvarscalar_{i+1} \dots
\outputvarscalar_{k^2+1}\}$ for $1 \leq i \leq k^2$.

\subsection{BDD}
Similar to the Sudoku challenge BDD-OIA also uses a direct and a
supervision factorization.  The direct factorization predicts the
object variables first and then the actions: $pa(\outputvarscalar_i) =
\{\inputvarscalar, \outputvarscalar_1 \dots \outputvarscalar_{i-1}\}$.
The supervision factorization is its reverse: it predicts the actions
followed by the latent object variables: $pa(\outputvarscalar_i) =
\{\inputvarscalar, \outputvarscalar_{i+1} \dots
\outputvarscalar_{25}\}$.

\section{P-values for the Two-Sided Welch Test}
\label{app:pvalue}

The two-sided Welch t-test is used to assess the statistical difference
among experimental results. In the tables, we consider the difference
significant if the associated p-value is less than 0.05. To get a more
nuanced picture, we here provide all the computed p-values in
Table~\ref{tab:pvalue}.

\begin{table}[htb]
  \centering
  \begin{tabular}{l r r r}
    \textbf{Experiment} & Best & Control & p-value\\
    \toprule
    Sudoku $4\times 4$ & $DF_{Inc}$ & DeepSoftLog & $0.15$ \\
    Sudoku $4\times 4$ & $DF_{Inc}$ & A-NeSI & $3.5 \times 10^{-6}$ \\
    \midrule
    Sudoku $9\times 9$ & $DF_{Lib}$ & DeepSoftLog & $0.077$ \\
    Sudoku $9\times 9$ & $DF_{Lib}$ & A-NeSI & $0.001$ \\
    \midrule
    BDD $mF1_y$ & $DF_{Lib}$ & PNP & $0.051$ \\
    \midrule
    BDD $mF1_c$ & $DF_{Lib}$ & NeSyDM & $8.6 \times 10^{-8}$ \\
    BDD $mF1_c$ & $DF_{Lib}$ & BEARS & $2.1 \times 10^{-7}$ \\
    \midrule
    BDD $ECE_c$ & $DF_{Lib}$ & NeSyDM & $1.2 \times 10^{-8}$ \\
    BDD $ECE_c$ & $DF_{Lib}$ & BEARS & $5.1 \times 10^{-6}$ \\
  \end{tabular}
  \caption{P-values of the two-sided Welch t-test, assessing the
    statistical difference among methods presented in
    Tables~\ref{tab:sudoku} and \ref{tab:bdd}.  }
  \label{tab:pvalue}
\end{table}

\end{document}